\documentclass{article} 
\usepackage{iclr2027_conference,times}

\usepackage{amsmath,amsfonts,bm}

\def\eqref#1{equation~\ref{#1}}

\def\1{\bm{1}}

\DeclareMathAlphabet{\mathsfit}{\encodingdefault}{\sfdefault}{m}{sl}
\SetMathAlphabet{\mathsfit}{bold}{\encodingdefault}{\sfdefault}{bx}{n}

\usepackage{hyperref}
\usepackage{url}
\usepackage{cleveref}
\usepackage{wrapfig}
\usepackage{booktabs}
\usepackage{array}  
\usepackage{pifont}

\usepackage{multirow}
\usepackage{caption}
\usepackage{subcaption}
\usepackage{xcolor}
\usepackage{algpseudocode}
\definecolor{lightblue}{RGB}{40,100,180}
\definecolor{mydarkblue}{rgb}{0,0.08,0.45}
\hypersetup{
  colorlinks=true,
  linkcolor=red,
  citecolor=mydarkblue}

\title{InkFlow: Beyond Style Transfer via\\
Writing Flow Learning for\\
Online Handwriting Generation}

\author{\textbf{Wei Pan}\textsuperscript{1},
\textbf{Xuhan Zheng}\textsuperscript{1},
\textbf{Hiuyi Cheng}\textsuperscript{1},
\textbf{Dezhi Peng}\textsuperscript{2},
\textbf{Minghui Liao}\textsuperscript{2},
\textbf{Lianwen Jin}\textsuperscript{1,3}\thanks{Corresponding author. Code available at \href{https://github.com/awei669/InkFlow}{https://github.com/awei669/InkFlow}.}\\
\textsuperscript{1}South China University of Technology \quad
\textsuperscript{2}Huawei Technologies Co., Ltd.\\
\textsuperscript{3}SCUT-Zhuhai Institute of Modern Industrial Innovation \\
\texttt{aaawei669@gmail.com, eelwjin@scut.edu.cn}
}

\usepackage{graphicx}

\iclrfinalcopy 
\begin{document}

\maketitle

\begin{abstract}

Stylized handwriting generation aims to synthesize new content with specific writer characteristics from reference handwriting samples. 
Existing methods typically follow the style transfer paradigm, extracting content-independent style features from reference handwriting and fusing them with target text features to generate stylized handwriting. 
In contrast, we view handwriting style as being reflected in the consistent writing patterns of a writer across different texts. A complete text--trajectory pair thus provides a concrete realization of a writer's style under a given content condition.
Based on this observation, we introduce \textbf{writing flow}, which characterizes handwriting through textual content and its corresponding handwritten realization rather than separately extracted style features.
We propose \textbf{InkFlow}, a writing-flow learning framework for online handwriting generation. InkFlow employs a latent diffusion framework with a task-aware VAE to learn a content- and style-aware handwriting latent space, and a reference--target conditioned Diffusion Transformer to learn transferable writing patterns directly from complete handwriting demonstrations within a unified feature space. Furthermore, we introduce a writing-flow alignment objective to better preserve reference writing characteristics.
Extensive experiments on the IAM-OnDB and OLHWDB-2.0-2.2 benchmarks demonstrate that InkFlow achieves strong performance in both content fidelity and writing style reproduction.

\end{abstract}

\begin{figure}[h]
    \centering
    \includegraphics[width=0.85\linewidth]{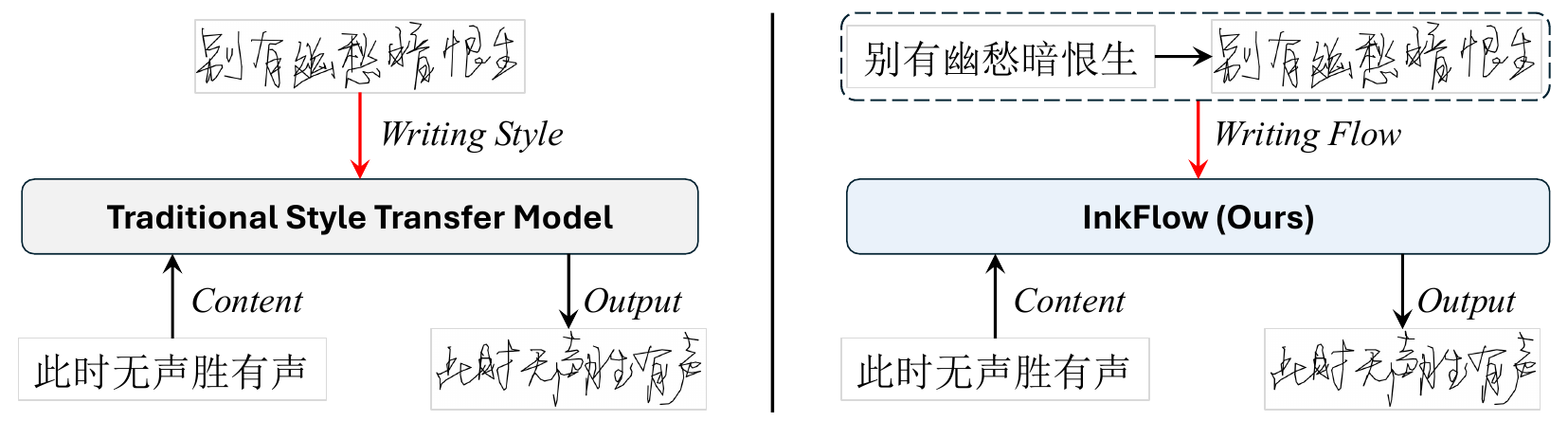}
    \caption{
    \textbf{Comparison of style conditioning strategies for handwriting generation.}
    Traditional methods construct style conditions by extracting explicit style features from reference handwriting alone.
    In contrast, \textbf{InkFlow (Ours)} uses a complete text--trajectory pair as a \textbf{writing flow} demonstration, enabling the model to learn transferable writing patterns within a unified feature space.}    
\label{fig_task_overview}
\end{figure}

\vspace{-2mm}
\section{Introduction}
\vspace{-1mm}
Stylized handwriting generation (SHG) aims to synthesize handwriting for a given text in the style of a specific writer based on reference handwriting samples, with broad applications in personalized digital writing, document generation, and human--computer interaction. Online handwriting generation models trajectory sequences with spatial and temporal dependencies, capturing the dynamic process of transforming textual content into handwriting trajectories. During this process, writer-specific characteristics are reflected not only in the resulting glyph shapes but also in stroke organization, pen movements, and transitions between characters. Therefore, learning transferable writing patterns from limited reference samples and applying them to new text while maintaining structural integrity and coherent writing dynamics across long text lines remains a central challenge in stylized online handwriting generation.

Existing methods typically follow the style transfer paradigm, assuming that handwriting style can be largely disentangled from content and transferred to new text. Under this assumption, previous studies~\citep{dai2023disentangling, ren2025decoupling, ren2023diff, liu2024elegantly, tang2021write, chang2022style, pan2026diffink, wang2026template} mainly focus on two aspects. First, they design robust style modeling modules to capture writer-specific characteristics from limited references, including global and local patterns, multi-scale structures, and different frequency components. Second, they develop effective content--style fusion and decoding mechanisms, often accompanied by auxiliary objectives to encourage content preservation and style consistency. As illustrated on the left side of Fig.~\ref{fig_task_overview}, these methods extract explicit style representations from reference handwriting and fuse them with target text features to generate stylized handwriting.

While effective, this paradigm typically extracts style features from reference handwriting without explicitly considering the corresponding textual content. It therefore requires disentangling style from content and subsequently fusing it with independently encoded target text features. This decoupling-and-fusion process may result in information loss, making generation performance highly dependent on the design of feature extraction and fusion modules.

In this work, we rethink SHG from the perspective of learning from complete handwriting demonstrations. We observe that the same writer exhibits relatively consistent writing patterns across different texts, while different writers may produce distinct handwriting trajectories for the same text. This suggests that handwriting style is inherently reflected in how a writer transforms textual content into handwriting trajectories. Understanding such patterns therefore requires considering both \textit{what is written} and \textit{how it is written}.

Based on this insight, we define \textbf{writing flow} as the transferable, writer-specific patterns governing the transformation from textual content to handwriting trajectories. We refer to a complete text--trajectory pair as a \textbf{writing flow demonstration}, which captures a concrete realization of a writer's writing flow for a given text. As illustrated on the right side of Fig.~\ref{fig_task_overview}, we reformulate SHG as \textbf{writing flow learning}, aiming to learn these writer-specific patterns directly from complete demonstrations and apply them to new textual content, without relying on a dedicated style encoder or explicit content--style fusion modules.

To this end, we propose \textbf{InkFlow}, a latent diffusion framework for writing flow learning in online handwriting generation. Specifically, we first construct a task-aware VAE latent space through content- and style-aware regularization, providing informative handwriting representations for subsequent writing flow modeling. Building on this latent space, we design a reference--target conditioned Diffusion Transformer that projects textual and handwriting features into a unified feature space. An asymmetric \textbf{Writing-Flow Mask} preserves the reference text--trajectory correspondence while enabling writing flow transfer to the target during denoising. Moreover, we leverage the style-aware feature space learned by the VAE to perform \textbf{Writing-Flow Alignment}, further improving writing style reproduction without introducing additional learnable modules. Extensive experiments on multiple online handwriting generation benchmarks demonstrate that InkFlow achieves strong performance in both content fidelity and writing style reproduction.

The main contributions of this work are summarized as follows:
1) We introduce the concept of \textbf{writing flow} and reformulate stylized handwriting generation as \textbf{writing flow learning}, shifting the focus from explicit style extraction and transfer to learning transferable, writer-specific writing patterns from complete text--trajectory demonstrations.
2) We propose \textbf{InkFlow}, a latent diffusion framework that integrates a task-aware VAE and a reference--target conditioned Diffusion Transformer within a unified feature space. We further introduce an asymmetric \textbf{Writing-Flow Mask} for writing flow modeling and transfer, together with \textbf{Writing-Flow Alignment} to enhance style reproduction.
3) We conduct extensive experiments on Chinese and English online handwriting generation benchmarks at the text-line level, demonstrating the strong performance of InkFlow in both content fidelity and writing style reproduction.

\section{Related Work}
\paragraph{Stylized Character Generation.}

Stylized generation has been widely studied in both font synthesis and handwriting generation. 
For font generation, existing methods typically learn character appearance from a small number of style references and transfer the extracted style to unseen characters~\citep{pan2023few, anna2026hqfont,lffont2024, qtfont2024, hfhfont2024, chen2025font, wang2023cffont, Cai_2026_CVPR_font, yang2024fontdiffuser}. 
For handwriting generation, a similar formulation has been adopted to synthesize writer-specific handwriting from reference samples~\citep{dai2023disentangling, tang2021write, li2024chwmaster, liu2024elegantly, pippi2025zero, ren2025decoupling, dai2024one, ren2023diff, tang2019fontrnn, HiSAC_2026_eccv, Dai_2025_ICCV, pan2026inkformer}. 
Despite differences in architecture and modality, most of these methods follow a common style-transfer paradigm, where content and style are treated as separable factors: style is explicitly encoded from reference samples and subsequently fused with content representations through feature fusion, cross-attention, or adaptive normalization.

This formulation generally assumes that writer style can be represented as an independent transferable factor extracted from reference handwriting. In contrast, InkFlow focuses on modeling the content-to-trajectory transformation itself as the transferable writing flow.

\paragraph{Diffusion Generative Models.}

Diffusion models~\citep{ho2020denoising} have achieved strong generative performance across a wide range of modalities. To improve efficiency, latent diffusion models~\citep{rombach2022high} perform the denoising process in a compact representation space learned by a variational autoencoder, while Diffusion Transformers~\citep{peebles2023scalable} replace convolutional U-Net backbones with Transformer architectures to enable more flexible global interactions and conditional modeling. These developments have also motivated diffusion-based handwriting generation methods~\citep{ren2023diff, ren2025decoupling,Dai_2025_ICCV,pan2026diffink,pan2026diffmath}.

InkFlow builds upon the latent diffusion and DiT paradigms, but focuses on reference-conditioned sequence generation. Rather than injecting a separately encoded style feature into the denoising network, our DiT jointly models reference textual content, reference handwriting trajectories, and target content, allowing writing-flow establishment and transfer to emerge through structured reference--target interactions in the latent space.

\begin{figure}[h]
    \centering
    \includegraphics[width=\linewidth]{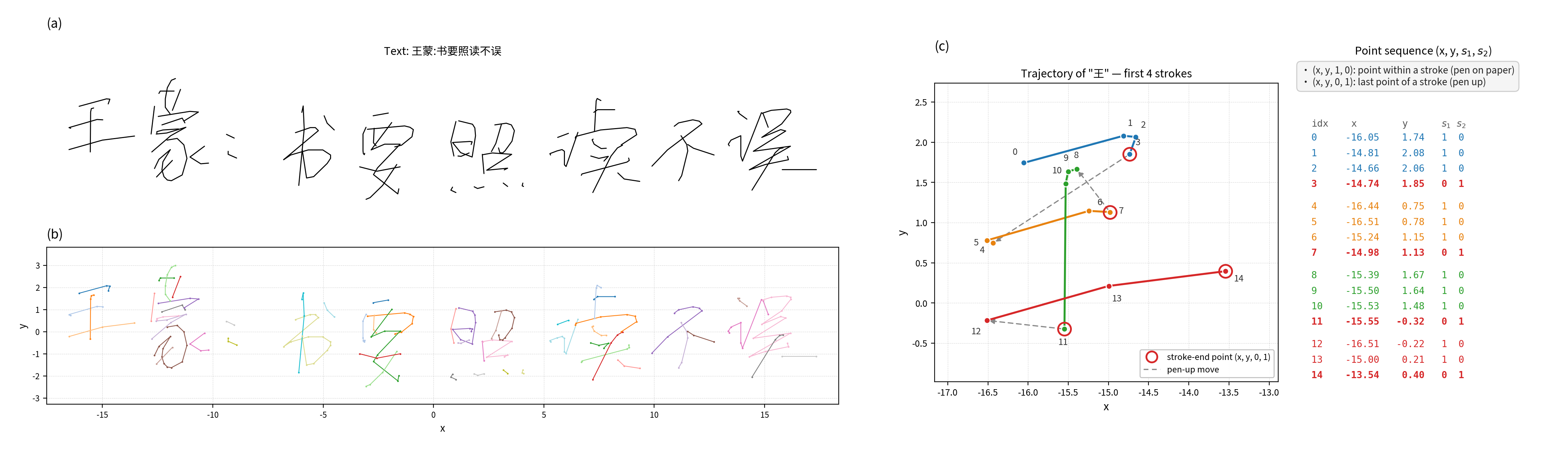}
    \captionsetup{skip=2pt}
    \caption{
        \textbf{Online handwriting data representation.}
        (a) Rendered text-line image of an online handwriting sample.
        (b) The corresponding handwriting trajectory represented in 
        the 2D coordinate space, where different colors indicate 
        individual strokes.
        (c) Detailed representation of the first character, 
        illustrating its ordered point sequence and the associated 
        pen-state information.
    }
    \label{fig_data}
\end{figure}

\section{Method}

\subsection{Problem Formulation}

\paragraph{Online Handwriting Data.}
Unlike offline handwriting images, online handwriting data records the sequential movement of the pen, preserving both spatial and temporal information, including stroke order and pen states. As illustrated in Fig.~\ref{fig_data}(a) shows the rendered image of a handwritten text line, while (b) presents its corresponding trajectory in the 2D coordinate space, where different colors indicate individual strokes. Fig.~\ref{fig_data}(c) further illustrates the first character as an ordered sequence of sampled points, together with their associated pen states.

Formally, an online handwriting sample is represented as a pair $(T, X)$, where $T = \{c_1, c_2, \ldots, c_k\}$ denotes the transcription containing $k$ characters, and $X = \{p_1, p_2, \ldots, p_N\}$ represents the corresponding time-ordered trajectory consisting of $N$ sampled points. Each point $p_i \in \mathbb{R}^{4}$ is represented as $(x_i, y_i, \mathbf{pen}_i)$, where $(x_i, y_i)$ denote the spatial coordinates and $\mathbf{pen}_i \in \{(1,0), (0,1)\}$ is a one-hot vector indicating the pen state (\textit{Pen Down} or \textit{Pen Up}). These pen states distinguish continuous strokes from pen-lifting transitions, preserving the temporal structure of handwriting.
We normalize trajectory coordinates following~\citep{zhang2017drawing} and apply the Ramer--Douglas--Peucker (RDP) algorithm~\citep{douglas1973algorithms} to remove redundant points from each stroke while preserving its geometric structure. For batch processing, trajectories are padded to the maximum sequence length within each batch using $(0,0,0,1)$.

\paragraph{Task Definition.}
Given a target text $T$ and reference information $\mathcal{R}$ characterizing a writer's distinctive writing patterns, SHG aims to generate a handwriting trajectory $X$ that preserves the target textual content and reproduces the reference writing style. This task can be formulated as
\begin{equation}
T\xrightarrow{\;\mathcal{R}\;}X.
\end{equation}
Different formulations of SHG primarily differ in how the reference information $\mathcal{R}$ is represented. A widely adopted paradigm is style transfer~\citep{dai2023disentangling, dai2024one, ren2023diff, ren2025decoupling, tang2021write,luo2022slogan}, where $\mathcal{R}$ is represented as an explicit style feature extracted from reference handwriting, i.e., $\mathcal{R}_{\mathrm{sty}} = E_s(X_{\mathrm{ref}})$, where $E_s$ denotes a style encoder. Under this paradigm, stylized handwriting generation is achieved through carefully designed style extraction and content--style fusion modules.

\subsection{From Style Transfer to Writing Flow Learning}
\paragraph{Motivation.}
A handwriting trajectory reflects both the structural constraints of its textual content and the individual writing habits of the writer. Without knowing the underlying text, it can be difficult to distinguish content-dependent variations from writer-specific characteristics. For instance, variations in stroke formation and character connections may arise from either the inherent structure of characters or the writer's habitual pen movements. The corresponding reference text provides explicit content information, allowing the model to interpret handwriting trajectories in the context of what is written. Inspired by recent studies on content--style interactions and transferable generation processes~\citep{chang2022style, Fu_2024_CVPR, Fu_2025_ICCV, wang2026inkspire, shin2026cashg}, we therefore propose to leverage the correspondence between reference text and handwriting trajectories to learn transferable writing patterns.

\paragraph{Writing Flow Formulation.}
We define \textbf{writing flow} as the transferable, writer-specific patterns governing the transformation from textual content to handwriting trajectories. Given a reference trajectory $X_{\mathrm{ref}}$ and its corresponding text $T_{\mathrm{ref}}$, obtained from dataset annotations or estimated using OCR, we represent the reference information as a complete \textbf{writing flow demonstration}, i.e., $\mathcal{R}_{\mathrm{flow}}=(T_{\mathrm{ref}}, X_{\mathrm{ref}})$. This paired demonstration explicitly describes both \emph{what is written} and \emph{how it is written}, providing a concrete realization of the writer's writing flow. Accordingly, we formulate SHG as \textbf{writing flow learning} and propose \textbf{InkFlow} to model the conditional distribution
\begin{equation}
X \sim p_{\theta}(X \mid T, T_{\mathrm{ref}}, X_{\mathrm{ref}}),
\end{equation}
where the model learns transferable writing patterns from the reference text--trajectory correspondence and applies them to the target text without explicitly extracting a separate style representation.

\begin{figure}[t]
    \centering
    \includegraphics[width=1\linewidth]{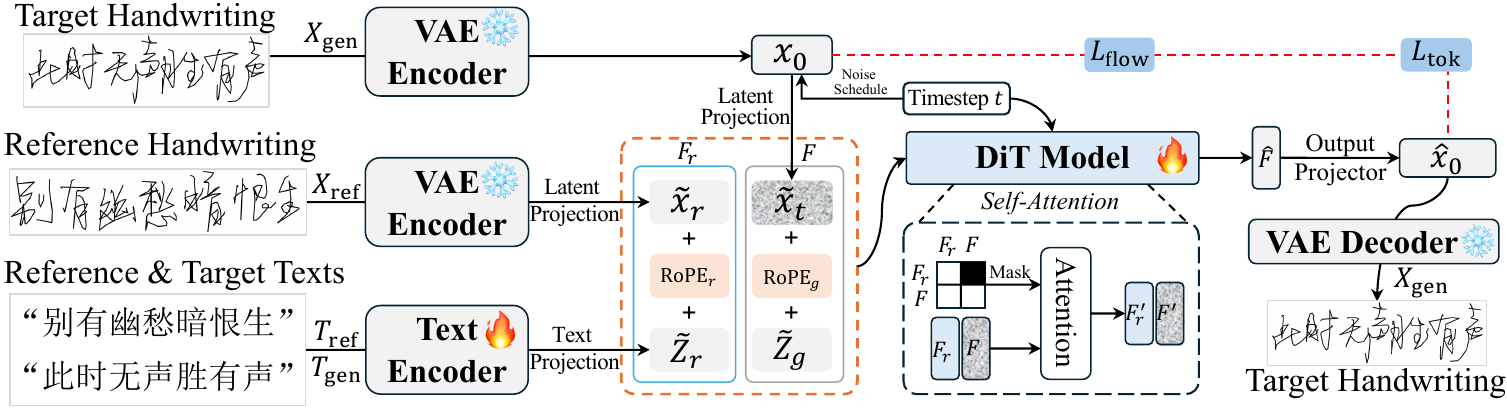}
    
    \caption{
    \textbf{Overview of InkFlow (Ours).}
    InkFlow constructs the reference representation $F_r$ from the text--trajectory pair $(T_{\mathrm{ref}}, X_{\mathrm{ref}})$ and the target representation $F$ from the target text $T_{\mathrm{gen}}$ and noisy handwriting latent.
    An asymmetric Writing-Flow Mask enables writing flow modeling and transfer within a unified feature space.
    Training employs a latent prediction loss $L_{\mathrm{tok}}$ and a writing-flow alignment loss $L_{\mathrm{flow}}$ to promote accurate prediction and writing style consistency.
    }

    \label{fig_model_main}
\end{figure}

\subsection{InkFlow Framework}

Building on Writing Flow formulation, we propose \textbf{InkFlow}, a latent diffusion framework for writing flow learning.
As illustrated in Fig.~\ref{fig_model_main}, InkFlow jointly models the reference text--trajectory pair $(T_{\mathrm{ref}}, X_{\mathrm{ref}})$ and the target text $T_{\mathrm{gen}}$ within a unified feature space, enabling personalized handwriting generation without a dedicated style encoder or explicit content--style fusion modules.

InkFlow consists of two components:
(1) a \textbf{Task-Aware VAE} that learns compact handwriting representations through content- and style-aware regularization, and
(2) a \textbf{Writing Flow DiT} that learns transferable writing patterns from reference demonstrations and applies them to target generation through an asymmetric Writing-Flow Mask.
Furthermore, we introduce Writing-Flow Alignment to enhance style consistency by leveraging the style-aware feature space learned by the VAE.

\begin{wrapfigure}{r}{0.63\linewidth}
    \vspace{-10pt}
    \centering
    \includegraphics[width=1\linewidth]{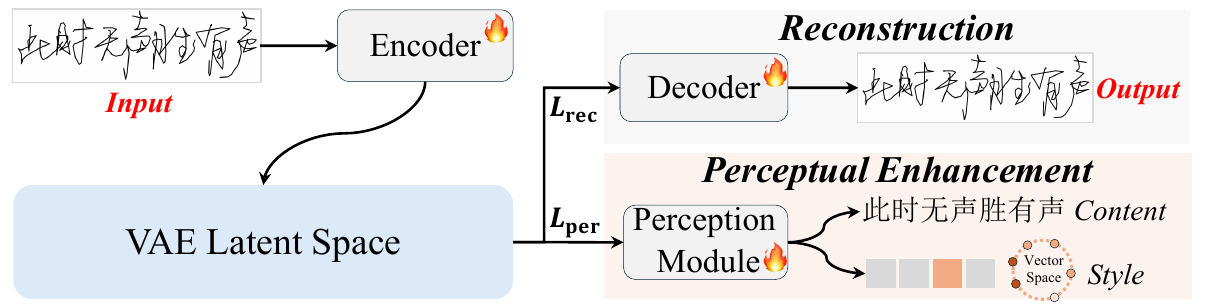}
    \caption{
    \textbf{Task-aware latent space learning.}
    A VAE is trained with trajectory reconstruction and perceptual enhancement objectives to learn a structured handwriting latent space.
    }
    \vspace{-10pt}
    \label{fig_model_vae}
\end{wrapfigure}

\subsubsection{Task-aware Variational Autoencoder}
\paragraph{Standard VAE Implementation.}
Online handwriting trajectories often contain redundant sampling points and local noise, resulting in long sequences that increase the complexity of generative modeling. To address this, we employ a sequence variational autoencoder (Sequence-VAE) to learn compact latent representations while preserving essential handwriting characteristics. As illustrated in Fig.~\ref{fig_model_vae}, the encoder first groups consecutive trajectory points into patches and employs Transformer layers to capture temporal dependencies and stroke structures. A subsequent temporal merging operation further reduces the sequence length, achieving an overall downsampling factor of eight. 
The resulting features are mapped to latent distributions with a feature dimension of $d_{\mathrm{vae}}$, from which latent sequences are sampled via reparameterization. The decoder then progressively upsamples the latent sequences and reconstructs the original trajectories non-autoregressively. For reconstruction, continuous pen coordinates are modeled using a Gaussian mixture model (GMM)~\citep{reynolds2015gaussian} with a negative log-likelihood loss, while discrete pen states are optimized using a classification loss. KL divergence regularization is additionally applied to constrain the latent distributions. 
Details are provided in Appendix~\ref{sec:vae_details}.

\paragraph{Perceptual Enhancement.}
While the standard VAE primarily focuses on trajectory reconstruction, its latent representations may not sufficiently preserve the content and style information required for downstream conditional generation. To address this, we introduce perceptual enhancement to encourage the shared latent space to retain both character-level content and writer-specific handwriting characteristics, providing a more informative and better-aligned representation for subsequent writing flow modeling. Specifically, a content-aware head $\mathcal{H}_{\mathrm{ctc}}$ employs CTC supervision~\citep{graves2006connectionist} to enhance content discriminability, while a style-aware head $\mathcal{H}_{\mathrm{sty}}$ encourages writer-discriminative representations. Following~\cite{pan2026diffink}, we adopt writer classification as the basic style supervision and further introduce Center Loss and Triplet Loss to improve intra-writer compactness and inter-writer separability.
The perceptual enhancement loss is defined in Eq.~\ref{eq:per_loss}, with implementation details provided in Appendix~\ref{sec:vae_details}.
\begin{equation}
    \mathcal{L}_{\mathrm{per}}
    =
    \underbrace{\mathcal{L}_{\mathrm{ctc}}}_{\text{Content-aware}}
    + \quad
    \underbrace{
    \mathcal{L}_{\mathrm{writer}}
    +0.01 * \mathcal{L}_{\mathrm{center}}
    +\mathcal{L}_{\mathrm{triplet}}
    }_{\text{Style-aware}}.
    \label{eq:per_loss}
\end{equation}

The overall training objective is formulated as:
\begin{equation}
    \mathcal{L}_{\mathrm{VAE}}
    =
    \mathcal{L}_{\mathrm{rec}}
    +
    1\times10^{-6} * \mathcal{L}_{\mathrm{KL}}
    +
    0.1 * \mathcal{L}_{\mathrm{per}}.
\end{equation}
After pretraining, the VAE is frozen for subsequent writing flow modeling, while the auxiliary perceptual heads are not required during generation.

\subsubsection{Writing Flow Learning with a Diffusion Transformer}

Building on the task-aware latent space, InkFlow employs a Diffusion Transformer (DiT)~\citep{peebles2023scalable} to learn transferable writing patterns without explicitly extracting a separate style representation. Given a writing flow demonstration $(T_{\mathrm{ref}}, X_{\mathrm{ref}})$ and target text $T_{\mathrm{gen}}$, the Writing Flow DiT models the reference text--trajectory correspondence and transfers the underlying writing patterns to target generation.

\paragraph{Writing Flow Representation.}
Following joint and in-context generative modeling paradigms that place conditioning information and generation states in a shared Transformer space~\citep{pmlr-v202-bao23a, Cao_2023_ICCV}, we represent the reference demonstration and target generation state within a unified feature space.
For textual content, following DiffInk~\citep{pan2026diffink}, $T_{\mathrm{ref}}$ and $T_{\mathrm{gen}}$ are embedded into $d_{\mathrm{text}}$-dimensional character representations and padded with a shared learnable token to match their corresponding handwriting latent sequence lengths.
The resulting sequences are processed by a lightweight ConvNeXt-V2~\citep{woo2023convnext} encoder and projected into the $d_{\mathrm{dit}}$-dimensional DiT hidden space, yielding the reference and target text features $\widetilde{z}_r$ and $\widetilde{z}_g$.
For handwriting, the frozen VAE encoder maps $X_{\mathrm{ref}}$ into a clean reference latent $x_r$ with feature dimension $d_{\mathrm{vae}}$, while the target stream uses the noisy latent $x_t$ at diffusion timestep $t$. Both are projected into the DiT hidden space, yielding $\widetilde{x}_r$ and $\widetilde{x}_t$.
We then combine the corresponding textual and handwriting features to construct the reference representation $F_r$ and the target representation $F$:
\begin{equation}
F_r = \widetilde{z}_r + \widetilde{x}_r + \mathrm{RoPE}_r,\qquad
F = \widetilde{z}_g + \widetilde{x}_t + \mathrm{RoPE}_g.
\label{eq:flow_feature}
\end{equation}
Here, $F_r$ encodes \emph{what is written} and \emph{how it is written}, providing the reference text--trajectory correspondence for writing flow learning, while $F$ combines the target text with its noisy handwriting state. The RoPE coordinates~\citep{su2024roformer} of the two streams are independently initialized from zero to preserve their respective temporal structures. Finally, $F_r$ and $F$ are concatenated along the sequence dimension as $F_{\mathrm{all}}=[F_r;F]$ for joint modeling in the Writing Flow DiT.

\paragraph{Writing Flow Modeling and Transfer.}
Standard self-attention would permit bidirectional interaction between the clean reference stream and the evolving noisy target stream. Since $F_r$ is intended to preserve a stable reference-side writing-flow representation, allowing the noisy target state to update it may interfere with the underlying reference content--trajectory correspondence. Following structured attention designs that regulate directional information flow between conditioning and prediction tokens~\citep{cao2024consistent}, we therefore introduce an asymmetric Writing-Flow Mask:
\begin{equation}
\mathrm{SelfAttn}(F_{\mathrm{all}};\mathbf{M}),
\qquad
\mathbf{M}=
\begin{bmatrix}
\mathbf{1}_{rr} & \mathbf{0}_{rg}\\
\mathbf{1}_{gr} & \mathbf{1}_{gg}
\end{bmatrix},
\quad
\mathbf{1}:\text{ attend},\;
\mathbf{0}:\text{ mask}.
\label{eq:flow_attention_mask}
\end{equation}
Here, rows correspond to queries and columns to keys and values. The mask preserves reference-to-reference, generation-to-reference, and generation-to-generation interactions, while blocking reference-to-generation attention. In this way, $F_r$ establishes the reference content-to-trajectory correspondence, while $F$ accesses and transfers the resulting writing flow during denoising without perturbing the reference representation.

After processing $F_{\mathrm{all}}$ with Writing Flow DiT, we retain the output features corresponding to the generation representation $F$ and project them through a linear prediction head back to the VAE latent space, yielding the predicted clean latent $\hat{x}_0$.

\paragraph{Diffusion Optimization Objective.}
Given the established writing flow, Writing Flow DiT performs conditional diffusion learning in the handwriting latent space. Let $x_0$ denote the clean target latent encoded by the frozen VAE. At diffusion timestep $t$, Gaussian noise is added according to
\begin{equation}
x_t
=
\sqrt{\bar{\alpha}_{t}}\,x_0
+
\sqrt{1-\bar{\alpha}_{t}}\,\epsilon,
\qquad
\epsilon\sim\mathcal{N}(0,I).
\label{eq:forward_diffusion}
\end{equation}
The model predicts the clean latent $\hat{x}_0$ from the noisy target latent under the reference and target conditions.
Following DiffInk~\citep{pan2026diffink}, we adopt the $x_0$-prediction formulation and optimize a token-level
reconstruction objective for diffusion denoising:
\begin{equation}
\mathcal{L}_{\mathrm{tok}}
=
\mathbb{E}_{t,\epsilon}
\left[
\left\|
x_0-\hat{x}_0
\right\|_2^2
\right].
\label{eq:token_diffusion_loss}
\end{equation}
In practice, we compute the mean squared error over valid latent tokens within each sample and then average the
resulting losses across the batch.
Although the token-level objective provides dense supervision for latent reconstruction, the reference condition is optimized only indirectly through the reconstruction error. Similar limitations have motivated prior conditional diffusion methods to introduce additional perceptual, contrastive, or guidance-based objectives for explicitly strengthening condition adherence~\citep{cao2024consistent, Yang_2023_ICCV, Luo_2024_CVPR, shen2024understanding, mayr2025zero}. In particular, uniformly averaging token-wise reconstruction errors does not explicitly emphasize the reference-dependent writing characteristics shared across the entire handwriting sequence. This issue is especially relevant to InkFlow, where such characteristics are not injected as an explicit style representation but must be inferred and transferred from the reference stream.

To provide more direct supervision for reference utilization, we introduce a \textbf{Writing-Flow Alignment} regularization by reusing the frozen style-aware head $\mathcal{H}_{\mathrm{sty}}$ learned during VAE training, providing an additional perceptual constraint without introducing extra learnable modules or annotations. Specifically, we compute
$\mathbf{s}^{\mathrm{pred}}=\mathcal{H}_{\mathrm{sty}}(\hat{x}_0)$ and
$\mathbf{s}^{\mathrm{ref}}=\mathcal{H}_{\mathrm{sty}}(x_r)$,
and optimize a reference-anchored supervised contrastive objective~\citep{khosla2020supervised, Yang_2023_ICCV}:
\begin{equation}
\mathcal{L}_{\mathrm{flow}}
=
\mathcal{L}_{\mathrm{con}}
\left(
\mathbf{s}^{\mathrm{pred}},
\mathbf{s}^{\mathrm{ref}},
y
\right),
\label{eq:flow_regularization}
\end{equation}
where $y$ denotes the writer identity. This objective pulls predictions toward references from the same writer while separating those from different writers, thereby strengthening the transfer of reference writing characteristics.
The overall diffusion objective is defined as: 
\begin{equation}
    \mathcal{L}_{\mathrm{diff}}
    =
    \mathcal{L}_{\mathrm{tok}}
    +
    \lambda_{\mathrm{flow}}
    \mathcal{L}_{\mathrm{flow}}.
    \label{eq:total_diffusion_loss}
\end{equation}
\paragraph{Inference with Classifier-Free Guidance.}
During inference, we first estimate the target trajectory length
using a reference-based strategy inspired by F5-TTS~\citep{chen2024f5}.
Assuming that the average number of trajectory points per character
is relatively consistent for the same writer, the target latent
sequence length is estimated as
\begin{equation}
\hat{L}_{\mathrm{gen}} = \left\lceil |X_{\mathrm{ref}}| \cdot |T_{\mathrm{gen}}| \,/\, (s \cdot |T_{\mathrm{ref}}|) \right\rceil.
\end{equation}
where $|\cdot|$ denotes the number of trajectory points or
text characters, and $s$ is the VAE downsampling factor.
We then initialize Gaussian noise
$x_T \in \mathbb{R}^{\hat{L}_{\mathrm{gen}} \times d}$,
where $d$ is the latent dimension.

For classifier-free guidance, we construct three prediction
branches: the full conditional prediction, the prediction without
the reference condition, and the unconditional prediction without
either the reference or target-text condition.
The final prediction is obtained by independently combining
content and reference guidance:
\begin{equation}
\hat{x}_0
=
\hat{x}_0^{\mathrm{uncond}}
+
w_c
\left(
\hat{x}_0^{\mathrm{ref\text{-}free}}
-
\hat{x}_0^{\mathrm{uncond}}
\right)
+
w_r
\left(
\hat{x}_0^{\mathrm{full}}
-
\hat{x}_0^{\mathrm{ref\text{-}free}}
\right),
\end{equation}
where $w_c$ and $w_r$ control the target-content and
reference-writing-flow guidance strengths, respectively.
We set $w_c=2.0$ and $w_r=1.5$ in all experiments.
DDIM~\citep{song2020denoising} sampling is performed with
20 inference steps and $\eta=0$.
The denoised target latent is finally decoded by the frozen
VAE decoder into an online handwriting trajectory.

\vspace{-2mm}
\section{Experiments}
\vspace{-2mm}
\subsection{Dataset \& Evaluation Metrics}
\vspace{-2mm}
We evaluate InkFlow on both Chinese and English online handwritten text-line datasets.
For Chinese handwriting, we train InkFlow on OLHWDB-2.0-2.2~\citep{liu2011casia}, using 815 writers and approximately 39,969 text lines for training.
The remaining 204 writers with approximately 10,061 text lines are used as the test set.
We additionally evaluate the model on the ICDAR-2013 text-line test set~\citep{yin2013icdar}, which contains 3,370 text lines from 60 writers.
For Chinese handwriting, we apply RDP with a simplification coefficient of 0.4 to remove redundant trajectory points.
For English handwriting, we use IAM-OnDB~\citep{liwicki2005iam}, with 200 writers and 8,742 text lines for training, and the remaining 28 writers and 1,251 text lines for evaluation.

We evaluate the generated handwriting in the offline image domain to reduce biases caused by differences in online sequence preprocessing across methods.
For content fidelity, following~\citep{pan2026diffink, Dai_2025_ICCV, yin2013icdar}, we report character accuracy rate (AR) and character correct rate (CR) for Chinese handwriting, and character error rate (CER) and word error rate (WER) for English handwriting.
For generation quality and handwriting fidelity, we adopt Fr\'echet Inception Distance (FID~\cite{heusel2017gans}) and Handwriting Distance (HWD~\cite{pippi2023hwd}) to measure distribution-level similarity and handwriting-style consistency, respectively.
In addition to these quantitative metrics, following~\cite{wang2026inkspire}, we conduct a user study to provide complementary human perceptual evaluation of the generated handwriting.

\subsection{Implementation Details}
The VAE downsamples handwriting trajectories by a factor of $s=8$, with a latent dimension of $d_{\mathrm{vae}}=384$, and is trained for 340K iterations using AdamW~\citep{loshchilov2017decoupled} with a learning rate of $5\times10^{-4}$. 
The text embedding dimension is set to $d_{\mathrm{text}}=512$. The Writing Flow DiT consists of 18 Transformer blocks with a hidden dimension of $d_{\mathrm{dit}}=896$ and is trained for 250K iterations using AdamW with a learning rate of $7.5\times10^{-5}$ and a writing-flow loss weight of $\lambda_{\mathrm{flow}}=0.005$. 
For diffusion modeling, we adopt 1,000 timesteps with a cosine noise schedule and perform inference using 20-step DDIM sampling. The reference and unconditional dropout probabilities are set to $p_r=0.2$ and $p_u=0.1$, respectively, while the content and reference guidance scales are set to $w_c=2.0$ and $w_r=1.5$.



\subsection{Main Results}

\begin{table}[t]
    \centering
    \scriptsize
    \captionsetup{skip=1pt}
    \setlength{\tabcolsep}{3.0pt}
    \renewcommand{\arraystretch}{1.08}

    \caption{
    Quantitative comparison of InkFlow with existing methods for Chinese handwritten text-line generation on the OLHWDB-2.0-2.2 benchmark.
    }
    \label{tab:quant_eval_chn}

    \resizebox{\linewidth}{!}{
    \begin{tabular}{
        cc|ccccc
        @{}p{14pt}@{}
        cc|cccc
    }
    \toprule

    \multicolumn{7}{c}{\textbf{End-to-End Text-line Generation}}
    &
    &
    \multicolumn{6}{c}{\textbf{Character-level Generation with Real Layout}}
    \\

    \cmidrule(lr){1-7}
    \cmidrule(lr){9-14}

    \textbf{Method} &
    \textbf{Venue} &
    \textbf{AR\%$\uparrow$} &
    \textbf{CR\%$\uparrow$} &
    \textbf{FID$\downarrow$} &
    \textbf{HWD$\downarrow$} &
    \textbf{User$\uparrow$} &
    &
    \textbf{Method} &
    \textbf{Venue} &
    \textbf{AR\%$\uparrow$} &
    \textbf{CR\%$\uparrow$} &
    \textbf{FID$\downarrow$} &
    \textbf{HWD$\downarrow$}
    \\

    \midrule

    OLHWG
    & ICLR'25
    & 91.95
    & 92.61
    & 8.18
    & 0.67
    & 18.21
    &
    &
    WriteLikeU
    & CGF'21
    & 93.26
    & 94.03
    & 7.12
    & 0.63
    \\

    DiffInk
    & ICLR'26
    & 93.75
    & 94.14
    & 5.42
    & 0.43
    & 32.74
    &
    &
    SDT
    & CVPR'23
    & 98.31
    & 98.98
    & 7.47
    & 0.66
    \\

    \textbf{InkFlow}
    & \textbf{Ours}
    & \textbf{95.78}
    & \textbf{96.02}
    & \textbf{2.30}
    & \textbf{0.29}
    & \textbf{49.05}
    &
    &
    EleWritten
    & ECCV'24
    & 93.93
    & 94.50
    & 11.77
    & 0.70
    \\

    \bottomrule
    \end{tabular}
    }
\end{table}

For Chinese handwritten text-line generation, we compare InkFlow with WriteLikeU~\citep{tang2021write}, SDT~\citep{dai2023disentangling}, EleWritten~\citep{liu2024elegantly}, OLHWG~\citep{ren2025decoupling}, and DiffInk~\citep{pan2026diffink}. For methods originally developed for isolated-character generation, we independently generate characters and reconstruct text lines using ground-truth character bounding boxes to provide a consistent layout protocol.

\begin{figure}[t]
    \centering
    \captionsetup{skip=1pt}
    \includegraphics[width=1\linewidth]{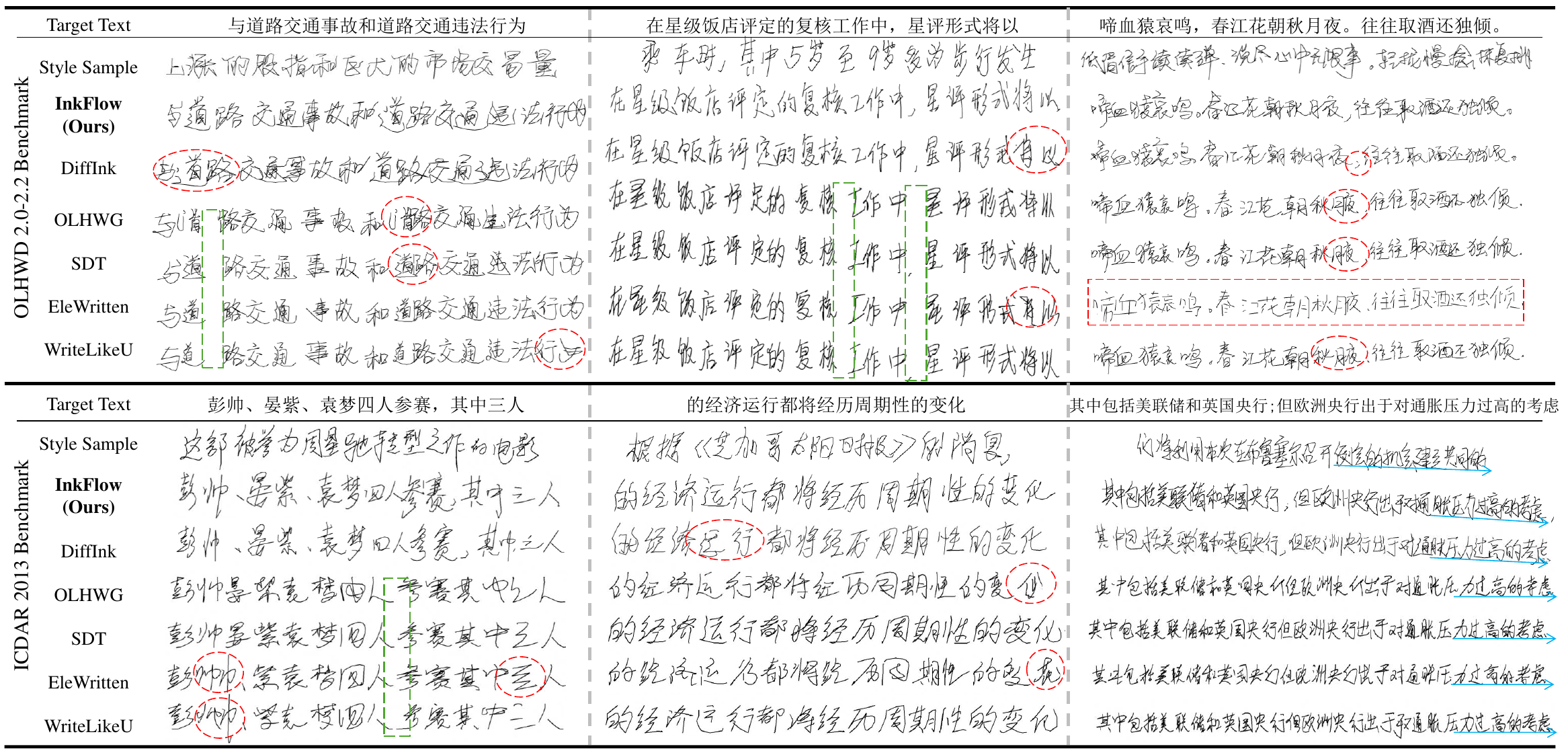}
    \caption{
    Qualitative comparison of text-line handwriting generation on the Chinese OLHWDB-2.0-2.2 and ICDAR-2013 benchmarks. Red regions indicate character-generation errors, green regions indicate local layout errors, and blue regions highlight global layout trends.
    }
    \label{fig:comparison_results}
\end{figure}

As shown in Tab.~\ref{tab:quant_eval_chn}, InkFlow achieves strong overall performance among end-to-end text-line generation methods. In terms of content accuracy, it improves AR/CR over DiffInk by 2.03/1.88 percentage points and over OLHWG by 3.83/3.41 percentage points, while also achieving lower FID and HWD. The qualitative results in Fig.~\ref{fig:comparison_results} and Fig.~\ref{fig:more_compare_chn} further show more natural text-line structures and stronger consistency with the reference handwriting.
Among character-level methods, SDT achieves the highest content accuracy. However, its FID and HWD remain worse than those of InkFlow. More generally, WriteLikeU, SDT, and EleWritten all obtain higher FID and HWD than the end-to-end methods DiffInk and InkFlow, suggesting that independently generated characters, even when composed with real layout information, still exhibit gap from natural text-line handwriting.

\begin{wraptable}{r}{0.46\linewidth}
    \centering
    \scriptsize
    \captionsetup{skip=1pt}
    \setlength{\tabcolsep}{4.0pt}
    \renewcommand{\arraystretch}{1.05}

    \caption{
    Quantitative comparison on the Chinese ICDAR-2013 benchmark.
    }
    \label{tab:quant_eval_icdar}

    \begin{tabular}{cccccc}
    \toprule
    \textbf{Method} &
    \textbf{AR\%$\uparrow$} &
    \textbf{CR\%$\uparrow$} &
    \textbf{FID$\downarrow$} &
    \textbf{HWD$\downarrow$} \\
    \midrule

    DiffInk (ICLR'26)
    & 93.79
    & 94.09
    & 4.64
    & 0.34 \\

    \textbf{InkFlow (Ours)}
    & \textbf{94.76}
    & \textbf{95.05}
    & \textbf{3.50}
    & \textbf{0.28} \\

    \bottomrule
    \vspace{-15pt}
    \end{tabular}
\end{wraptable}

We further evaluate InkFlow on ICDAR-2013. Since character-level bounding-box annotations are unavailable, character-based baselines cannot be evaluated under the same composition protocol, and we therefore compare with the end-to-end method DiffInk. As shown in Tab.~\ref{tab:quant_eval_icdar}, InkFlow improves AR/CR by 0.97/0.96 percentage points over DiffInk, while reducing FID/HWD by 1.14/0.06.

\vspace{-3mm}
\subsection{Ablation Study}
\vspace{-2mm}
\paragraph{Ablation on Task-Aware VAE.}
As shown in Tab.~\ref{tab:vae_perceptual_ablation}, perceptual enhancement consistently improves downstream generation performance on both datasets. Compared with the regularization strategy adopted in DiffInk~\citep{pan2026diffink}, our enhanced regularization further improves writing style reproduction. To better understand these improvements, we visualize the style-aware feature space under different VAE configurations in Fig.~\ref{fig:style_alignment_tsne}. While writer classification supervision establishes clear writer-specific clusters, the additional metric learning objectives further improve intra-writer compactness and separate samples with similar writing styles that are otherwise difficult to distinguish. These observations suggest that enhanced style-aware supervision encourages the VAE to preserve more discriminative writer-specific characteristics, providing a more effective representation basis for downstream writing flow modeling. Further analysis is provided in Appendix~\ref{sec_latent_analysis}.

\begin{table}[t]
    \centering
    \scriptsize
    \captionsetup{skip=1pt}
    \setlength{\tabcolsep}{7pt}
    \renewcommand{\arraystretch}{1.05}

    \caption{Ablation study on the impact of VAE components on downstream handwriting generation performance. Compared with the regularization strategy in DiffInk~\citep{pan2026diffink}, our enhanced regularization achieves better writing style reproduction.}
    \label{tab:vae_perceptual_ablation}

    \begin{tabular}{llcccc}
    \toprule
    \textbf{Dataset} & \textbf{VAE Objective} &
    \textbf{AR\%~$\uparrow$} &
    \textbf{CR\%~$\uparrow$} &
    \textbf{FID~$\downarrow$} &
    \textbf{HWD~$\downarrow$} \\
    \midrule

    \multirow{3}{*}{ICDAR-2013}
    & Reconstruction Only
    & 93.35 & 94.63 & 4.12 & 0.32 \\

    & + Regularization~\citep{pan2026diffink}$^{\dagger}$
    & 94.22 & 94.85 & 3.82 & 0.30 \\

    & + Enhanced Regularization (Ours)
    & \textbf{94.76}
    & \textbf{95.05}
    & \textbf{3.50}
    & \textbf{0.28} \\
    \midrule

    \multirow{3}{*}{OLHWDB-2.0-2.2}
    & Reconstruction Only
    & 94.80 & 95.68 & 2.74 & 0.33 \\

    & + Regularization~\citep{pan2026diffink}$^{\dagger}$
    & 95.31 & 95.88 & 2.54 & 0.31 \\

    & + Enhanced Regularization (Ours)
    & \textbf{95.78}
    & \textbf{96.02}
    & \textbf{2.30}
    & \textbf{0.29} \\
    \bottomrule
    \end{tabular}


    \parbox{0.98\linewidth}{
    \scriptsize
    $^{\dagger}$ Regularization follows DiffInk~\citep{pan2026diffink}, incorporating CTC and writer classification losses. Our enhanced regularization further introduces Center and Triplet losses to improve writer discriminability.}
\end{table}

\begin{table}[t]
    \centering
    \scriptsize
    \setlength{\tabcolsep}{7pt}
    \captionsetup{skip=1pt}
    \renewcommand{\arraystretch}{1.05}

    \caption{
    Ablation study of Writing Flow DiT. The Writing-Flow Mask improves content accuracy, while Writing-Flow Alignment further improves generation quality in terms of FID and HWD.
    }
    \label{tab:dit_ablation}

    \begin{tabular}{llccccc}
    \toprule
    \textbf{Dataset} & \textbf{Model Variant} &
    \textbf{AR\%~$\uparrow$} &
    \textbf{CR\%~$\uparrow$} &
    \textbf{FID~$\downarrow$} &
    \textbf{HWD~$\downarrow$} \\
    \midrule

    \multirow{4}{*}{ICDAR-2013}

    & Baseline Model$^{\dagger}$
    & 92.52
    & 93.34
    & 4.51
    & 0.36 \\
    
    & + Writing-Flow
    & 93.25
    & 93.89
    & 4.20
    & 0.29 \\

    & + Writing-Flow Mask
    & \textbf{94.89}
    & \textbf{95.19}
    & 4.07
    & 0.31  \\

    & + Writing-Flow Alignment
    & 94.76
    & 95.05
    & \textbf{3.50}
    & \textbf{0.28}\\
    \midrule

    \multirow{4}{*}{OLHWDB-2.0-2.2}
    & Baseline Model$^{\dagger}$
    & 94.12
    & 94.87
    & 3.13
    & 0.34\\
    
    & + Writing-Flow
    & 94.75
    & 95.17
    & 2.75
    & 0.30\\

    & + Writing-Flow Mask
    & \textbf{95.83}
    & \textbf{96.05}
    & 2.53
    & 0.33 \\

    & + Writing-Flow Alignment
    & 95.78
    & 96.02
    & \textbf{2.30}
    & \textbf{0.29} \\
    \bottomrule
    \end{tabular}
    
    \parbox{0.98\linewidth}{
    \scriptsize
    $^{\dagger}$ The baseline directly uses VAE-encoded reference trajectories as style conditions without incorporating the corresponding reference text.}
\end{table}

\begin{table}[t]
    \centering
    \scriptsize
    \captionsetup{skip=1pt}
    \caption{
        Ablation study of different style reference strategies for generating
        handwriting trajectories $X_{\mathrm{gen}}$ given target text
        $T_{\mathrm{gen}}$ and reference handwriting $X_{\mathrm{ref}}$.
    }
    \label{tab:writing_flow_ablation}
    \setlength{\tabcolsep}{5pt}
    \renewcommand{\arraystretch}{1.15}
    \begin{tabular}{llccccc}
        \toprule
        \textbf{Dataset}
        & \textbf{Reference Type}
        & \textbf{Reference Representation}
        & \textbf{AR} $\uparrow$
        & \textbf{CR} $\uparrow$
        & \textbf{FID} $\downarrow$
        & \textbf{HWD} $\downarrow$ \\
        \midrule
        \multirow{3}{*}{ICDAR-2013}
        & Trajectory-based
        & $E_{\mathrm{vae}}(X_{\mathrm{ref}})$
        & 94.16 & 94.75 & 4.31 & 0.35 \\
        & Style-based
        & $E_s(X_{\mathrm{ref}}) ^{\dagger}$
        & 94.23 & 94.89 & 4.21 & 0.34 \\
        & Writing Flow (Ours)
        & $(T_{\mathrm{ref}}, E_{\mathrm{vae}}(X_{\mathrm{ref}}))$
        & \textbf{94.76} & \textbf{95.05}
        & \textbf{3.50} & \textbf{0.28} \\
        \midrule
        \multirow{3}{*}{OLHWDB-2.0-2.2}
        & Trajectory-based
        & $E_{\mathrm{vae}}(X_{\mathrm{ref}})$
        & 95.03 & 95.47 & 3.03 & 0.37 \\
        & Style-based
        & $E_s(X_{\mathrm{ref}})^{\dagger}$
        & 95.13 & 95.92 & 2.98 & 0.35 \\
        & Writing Flow (Ours)
        & $(T_{\mathrm{ref}}, E_{\mathrm{vae}}(X_{\mathrm{ref}}))$
        & \textbf{95.78} & \textbf{96.02}
        & \textbf{2.30} & \textbf{0.29} \\
        \bottomrule
    \end{tabular}
    
    
    \parbox{0.98\linewidth}{
        \scriptsize
        $^{\dagger}$ $E_s$ denotes explicit style feature extraction using our
        pretrained VAE encoder and style-aware head $\mathcal{H}_{\mathrm{sty}}$,
        whose writer discriminability has been validated through writer retrieval
        experiments. 
    }
\end{table}

\begin{wrapfigure}{r}{0.58\linewidth}
    \vspace{-12pt}
    \centering
    \includegraphics[width=0.95\linewidth]{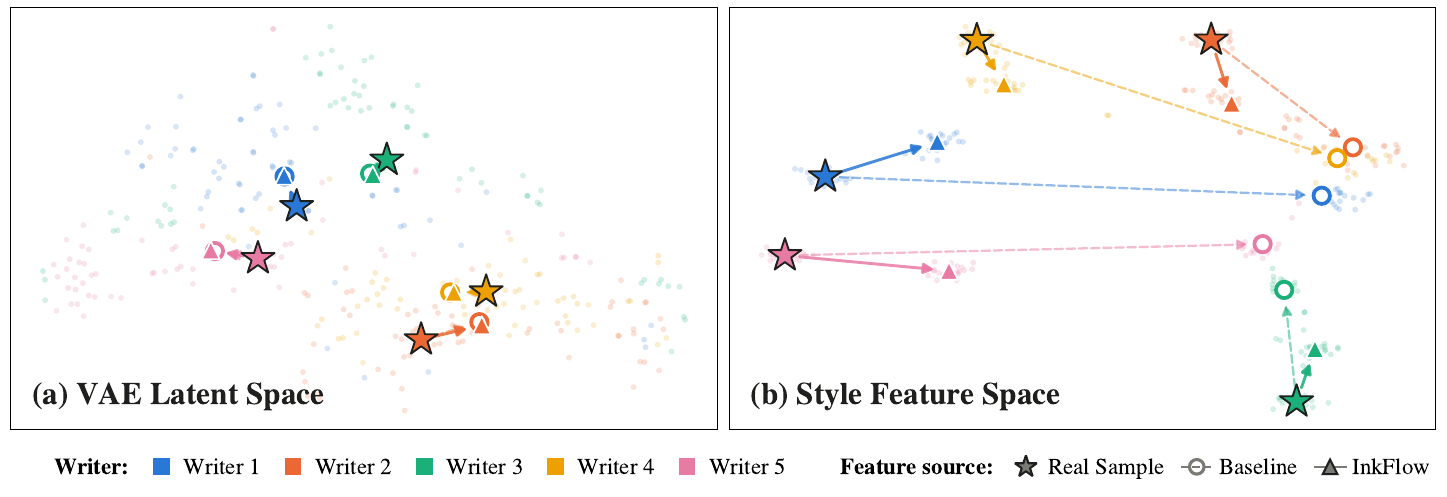}
    \vspace{-10pt}
    \caption{
    \textbf{Effect of Writing-Flow Alignment.}
    t-SNE visualization of five writers in (a) the VAE latent space and (b) the style-aware feature space. Writing-Flow Alignment brings generated samples closer to real handwriting, particularly in the style-aware space.
    }
    \vspace{-10pt}
    \label{fig:writing_flow}
\end{wrapfigure}

\vspace{-3mm}
\paragraph{Ablation on Writing Flow DiT.}
Tab.~\ref{tab:dit_ablation} evaluates the key designs of Writing Flow DiT through progressive ablation. The baseline uses only the reference trajectory latent $x_{\mathrm{ref}}$ as the reference condition, without reference text, Writing-Flow Mask, or Writing-Flow Alignment. 
We then introduce the reference text $T_{\mathrm{ref}}$ to establish the content--trajectory correspondence required for writing-flow modeling, which consistently improves both content accuracy and generation quality. Building on this formulation, the Writing-Flow Mask further regulates information flow between the reference and generation streams and yields substantial gains in AR and CR. Finally, Writing-Flow Alignment improves reference consistency and further reduces FID and HWD. 
The effect of Writing-Flow Alignment is further illustrated through t-SNE feature visualization in Fig.~\ref{fig:writing_flow}, where generated samples become more closely aligned with the corresponding real-writer clusters, particularly in the style-aware feature space.

\begin{wraptable}{r}{0.48\linewidth}
    \centering
    \vspace{-12pt}
    \scriptsize
    \captionsetup{skip=1pt}
    \setlength{\tabcolsep}{3.0pt}
    \renewcommand{\arraystretch}{1.05}

    \caption{
    Quantitative comparison on the IAM-OnDB benchmark.
    }
    \label{tab:quant_eval_eng}

    \begin{tabular}{cccccc}
    \toprule
    \textbf{Method} &
    \textbf{Venue} &
    \textbf{CER\%$\downarrow$} &
    \textbf{WER\%$\downarrow$} &
    \textbf{FID$\downarrow$} &
    \textbf{HWD$\downarrow$} \\
    \midrule

    DeepWriting
    & CHI'18
    & 8.94
    & 29.68
    & 15.18
    & 0.63 \\

    DiffInk
    & ICLR'26
    & 8.13
    & 25.96
    & 12.48
    & 0.52 \\

    \midrule

    \textbf{InkFlow}
    & \textbf{Ours}
    & \textbf{7.98}
    & \textbf{24.48}
    & \textbf{11.41}
    & \textbf{0.51} \\

    \bottomrule
    \vspace{-15pt}
    \end{tabular}
\end{wraptable}

\vspace{-3mm}

\paragraph{Ablation on Style Reference Strategies.}
We compare three style reference strategies: VAE-encoded handwriting trajectories, explicitly extracted style features, and our writing flow representation. As shown in Tab.~\ref{tab:writing_flow_ablation}, explicit style conditioning slightly improves generation performance over trajectory-based conditioning, while writing flow achieves the best results across all metrics on both datasets. Handwriting style is a high-level representation extracted from the original handwriting features. Therefore, explicit style modeling often requires carefully designed style encoders and feature fusion mechanisms. In contrast, writing flow directly leverages the correspondence between reference text and handwriting trajectories in a unified feature space, achieving better content fidelity and writing style reproduction with a simpler framework.

\vspace{-4mm}
\subsection{Applying to Other Languages}
\begin{figure}[t]
    \centering
    \captionsetup{skip=1pt}
    \includegraphics[width=0.8\linewidth]{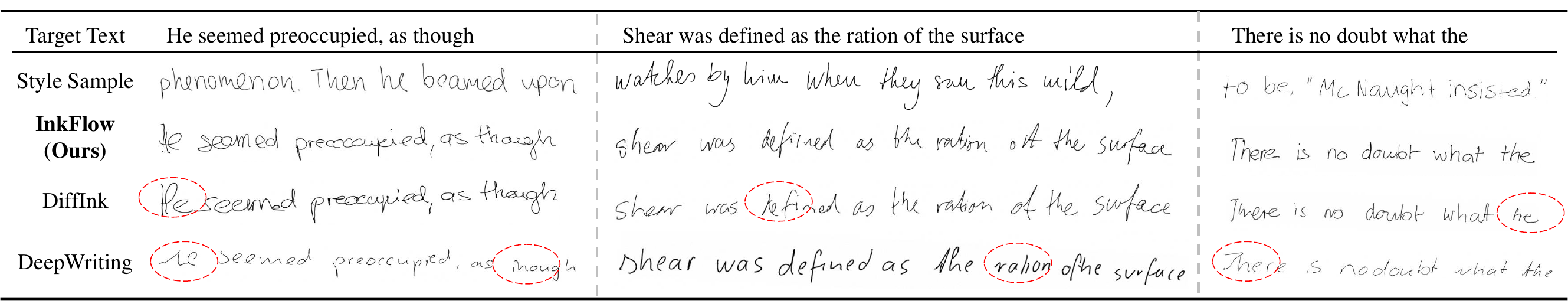}
   \caption{
    Qualitative comparison of English handwriting generation on IAM-OnDB.
    InkFlow (Ours) achieves better content fidelity and writing style reproduction.
}
    \label{fig:comparison_results_eng}
\end{figure}

\vspace{-2mm}
We further evaluate InkFlow on the IAM-OnDB benchmark to examine its applicability to English online handwriting generation. As shown in Tab.~\ref{tab:quant_eval_eng}, InkFlow outperforms DeepWriting~\citep{aksan2018deepwriting} and DiffInk~\citep{pan2026diffink} across all reported metrics, achieving lower CER and WER as well as improved FID and HWD. The qualitative comparisons in Fig.~\ref{fig:comparison_results_eng} are consistent with these quantitative gains: InkFlow more faithfully preserves the writing characteristics of the reference samples while maintaining higher content accuracy in the generated text lines. Compared with DiffInk and DeepWriting, the generated handwriting exhibits stronger overall style consistency and a more coherent text-line structure. Additional qualitative results are provided in Fig.~\ref{fig:more_compare_eng} and Fig.~\ref{fig:more_results_eng}.

\vspace{-4mm}
\section{Conclusion}
\vspace{-4mm}
In this work, we revisit stylized handwriting generation from the perspective of what should be transferred across different texts. We introduce \textbf{writing flow} as the transferable, writer-specific patterns governing the transformation from text to handwriting trajectories. We propose \textbf{InkFlow}, a latent diffusion framework that learns these patterns from complete text--trajectory demonstrations within a unified feature space. InkFlow integrates a task-aware VAE, a Writing Flow DiT with an asymmetric Writing-Flow Mask, and Writing-Flow Alignment. Extensive experiments on Chinese and English online handwriting benchmarks demonstrate strong content fidelity and writing style reproduction, supporting writing flow learning as an effective alternative to conventional style transfer.

\subsection*{Acknowledgments}

This research is supported in part by the National Natural Science Foundation of China (Grant No. 62476093), the Natural Science Foundation of Guangdong Province (Grant No. 2026A1515012038), the China Postdoctoral Science Foundation (Grant No. 2026M791625), the Postdoctoral Fellowship Program (Grade B) of the China Postdoctoral Science Foundation (Grant No. GZB20260386), and the High Performance Computing Platform at South China University of Technology.

\subsection*{AI use statement}

In this work, we used generative AI tools to assist with language editing, as well as environment configuration and data processing during the reproduction of baseline methods. All AI-assisted outputs were reviewed and verified by the authors. We take full responsibility for the final content of this work.

\subsection*{Ethics statement}

All datasets used in this work are publicly available research datasets and are used in accordance with their original research purposes and licenses. 
We do not collect or release any additional personally identifiable information. 
Our method is developed for research on online handwriting generation, and generated samples are intended solely for legitimate research and educational use.

\subsection*{Reproducibility statement}

The supplementary material provides detailed descriptions of the model architecture and training configurations. In addition, we will publicly release the source code and model configurations to facilitate future research in this field.

\bibliography{iclr2027_conference}
\bibliographystyle{iclr2027_conference}

\clearpage
\appendix
\section*{Appendix}

\section{Implementation Details}

\subsection{Details of Task-Aware VAE}
\label{sec:vae_details}

\paragraph{Reconstruction and KL Regularization.}
As the latent modeling module of InkFlow, the task-aware VAE learns compact handwriting representations for subsequent writing flow learning. Given an online handwriting trajectory $X\in\mathbb{R}^{N\times4}$, the encoder first partitions the input sequence into non-overlapping patches of four consecutive points and linearly projects each patch into a 256-dimensional embedding. After positional encoding, a 4-layer Transformer encoder with 4 attention heads captures temporal dependencies and stroke structures. Adjacent pairs of tokens are then concatenated and linearly projected into a 384-dimensional feature space, yielding a representation of size $N/8\times384$ with an overall temporal compression ratio of $8\times$. Two separate linear layers predict the mean and log-variance of the latent distribution, from which latent representations are sampled via reparameterization. The decoder progressively restores the original temporal resolution through three 1D transposed convolutional layers, each with a kernel size of 4 and a stride of 2, followed by a GELU activation. The upsampled features are further processed by a 4-layer Transformer with a hidden dimension of 384 and 4 attention heads, followed by a linear projection for trajectory reconstruction.

The final decoder output has a dimensionality of $N\times122$, where 120 dimensions parameterize a 20-component Gaussian mixture model (GMM) for continuous $(x,y)$ coordinate prediction, and the remaining two dimensions are used for pen-state classification. For each valid timestep $t$, let $\mathbf{p}_t=(x_t,y_t)$ denote the ground-truth coordinate. The GMM reconstruction loss is defined as
\begin{equation}
\mathcal{L}_{\mathrm{gmm}}
=
-\frac{1}{T}
\sum_{t=1}^{T}
\log
\left(
\sum_{m=1}^{M}
\pi_{m,t}
\mathcal{N}
\left(
\mathbf{p}_t
\mid
\boldsymbol{\mu}_{m,t},
\boldsymbol{\Sigma}_{m,t}
\right)
\right),
\label{eq:gmm_loss}
\end{equation}
where $T$ denotes the number of valid trajectory points, $M=20$ is the number of Gaussian components, and $\pi_{m,t}$, $\boldsymbol{\mu}_{m,t}$, and $\boldsymbol{\Sigma}_{m,t}$ denote the mixture weight, mean, and covariance matrix of the $m$-th Gaussian component at timestep $t$, respectively. 
Pen-state prediction is formulated as a 2-way classification problem and optimized using focal loss~\citep{lin2017focal} defined as Eq.~\ref{eq:pen_loss_focal}, where $y_{t,k}^{\mathrm{pen}}$ and $p_{t,k}^{\mathrm{pen}}$ denote the ground-truth label and predicted probability of pen-state class $k$, respectively.
\begin{equation}
\mathcal{L}_{\mathrm{pen}}
=
-\frac{1}{T}
\sum_{t=1}^{T}
\sum_{k=1}^{2}
\alpha_k
(1-p_{t,k}^{\mathrm{pen}})^{\gamma}
y_{t,k}^{\mathrm{pen}}
\log p_{t,k}^{\mathrm{pen}},
\label{eq:pen_loss_focal}
\end{equation}

Following the standard VAE formulation~\cite{kingma2013auto}, a KL divergence term is additionally used to regularize the posterior distribution:
$
\mathcal{L}_{\mathrm{kl}}
=
D_{\mathrm{KL}}
\left(
q_\phi(x|X)
\;\|\;
\mathcal{N}(0,I)
\right).
\label{eq:vae_kl}
$

\paragraph{Content- and Style-Aware Perceptual Enhancement.}
Beyond trajectory reconstruction, we introduce lightweight perceptual supervision to encourage the latent space to preserve both textual structure and writer-specific handwriting characteristics.

For content awareness, a Transformer-based recognition head $\mathcal{H}_{\mathrm{ctc}}$ predicts character sequences from the latent representation and is optimized with CTC loss~\citep{graves2006connectionist}:
\begin{equation}
\mathcal{L}_{\mathrm{ctc}}
=
\mathrm{CTC}
\left(
\mathcal{H}_{\mathrm{ctc}}(x),
\mathbf{y}^{\mathrm{text}}
\right).
\label{eq:vae_ctc_loss}
\end{equation}

For style awareness, a style-aware head $\mathcal{H}_{\mathrm{sty}}$ maps the latent sequence to a global writer representation $\mathbf{s}=\mathcal{H}_{\mathrm{sty}}(x)$. We jointly employ writer classification, center loss~\citep{wen2016discriminative}, and triplet loss~\citep{schroff2015facenet} to enhance writer discriminability, intra-writer compactness, and inter-writer separability, respectively:
\begin{equation}
\mathcal{L}_{\mathrm{sty}}
=
\mathcal{L}_{\mathrm{cls}}
+
0.01\,\mathcal{L}_{\mathrm{cen}}
+
\mathcal{L}_{\mathrm{tri}}.
\label{eq:vae_style_loss}
\end{equation}
The overall VAE training objective is formulated as
\begin{equation}
\mathcal{L}_{\mathrm{VAE}}
=
\mathcal{L}_{\mathrm{gmm}}
+
\mathcal{L}_{\mathrm{pen}}
+
10^{-6}\,\mathcal{L}_{\mathrm{kl}}
+
0.1\,(\mathcal{L}_{\mathrm{ctc}}+\mathcal{L}_{\mathrm{sty}}).
\label{eq:vae_loss}
\end{equation}

\subsection{Evaluation Metrics}
\label{sec:metrics}

To evaluate textual correctness, we employ a self-deployed HunyuanOCR~\citep{HunyuanOCR_2025} model as the recognition evaluator. On real test samples, it achieves 96.92\% AR and 97.16\% CR on OLHWDB-2.0-2.2~\citep{liu2011casia}, 94.18\% AR and 94.64\% CR on ICDAR-2013~\citep{yin2013icdar}, and 2.20\% CER and 13.55\% WER on IAM-OnDB. For Chinese handwriting, we report Accurate Rate (AR) and Correct Rate (CR) following~\citep{yin2013icdar}, where $N_t$ is the number of ground-truth characters and $D_e$, $S_e$, and $I_e$ denote deletion, substitution, and insertion errors:
\begin{equation}
\text{AR}=(N_t-D_e-S_e-I_e)/N_t\times100\%,\quad
\text{CR}=(N_t-D_e-S_e)/N_t\times100\%.
\label{eq:ar_cr}
\end{equation}
For English handwriting on IAM-OnDB, we report Character Error Rate (CER) and Word Error Rate (WER), both computed based on edit distance.
For generation quality, Fr\'echet Inception Distance~\citep{heusel2017gans} (FID) is computed on complete rendered text-line images. HWD~\citep{pippi2023hwd} is evaluated using its official implementation, without resizing either real or generated handwriting samples.

\paragraph{User Study.}
We conduct a user study to evaluate writing naturalness and style reproduction. To ensure style diversity, we select 10 writers from the OLHWDB-2.0-2.2 test set based on feature distances in the VAE style-aware feature space. All methods generate handwriting using identical reference samples and randomly sampled target texts. To reduce the influence of obvious content errors, we retain only sample groups where all methods achieve a text-line-level AR of at least 90\%, selecting three groups per writer for a total of 30 groups.
Each question presents a reference sample and three randomly ordered results from OLHWG, DiffInk, and InkFlow, with method identities hidden. Participants select the best result based on (i) global writing naturalness, including layout, spacing, and character connections, and (ii) local style reproduction, including character shapes and stroke characteristics, while disregarding minor content errors as much as possible.
A total of 28 participants provide 840 valid votes. The user preference score is calculated as the percentage of votes received by each method. OLHWG, DiffInk, and InkFlow achieve 18.21\%, 32.74\%, and 49.05\%, respectively, demonstrating the overall perceptual advantage of InkFlow.

\vspace{-2mm}
\section{Additional Experimental Results}
\vspace{-2mm}
\subsection{Analysis of Task-Aware Latent Representations}
\label{sec_latent_analysis}

Perceptual enhancement aims to preserve more content- and style-related information in VAE latent representations, thereby reducing the burden on the downstream generation model. To investigate its effectiveness, we analyze the learned representations through handwriting recognition, writer retrieval, and feature space visualization.

\paragraph{Content Information Preservation.}
To evaluate content information preservation, we freeze the pretrained VAE encoders and independently train identical handwriting recognition models on their latent representations. We compare the standard VAE with its enhanced regularization and evaluate recognition performance using AR and CR on two independent test sets. Higher recognition accuracy indicates that the latent representations preserve more recognizable textual information.

\begin{table}[h]
    \centering
    \scriptsize
    \captionsetup{skip=1pt}
    \caption{Content recognition performance on frozen VAE latent representations.}
    \label{tab:latent_content}
    \setlength{\tabcolsep}{8pt}
    \renewcommand{\arraystretch}{1.1}
    \begin{tabular}{lcccc}
        \toprule
        \multirow{2}{*}{\textbf{VAE Configuration}}
        & \multicolumn{2}{c}{\textbf{ICDAR-2013}}
        & \multicolumn{2}{c}{\textbf{OLHWDB-2.0-2.2}} \\
        \cmidrule(lr){2-3}
        \cmidrule(lr){4-5}
        & \textbf{AR\% $\uparrow$}
        & \textbf{CR\% $\uparrow$}
        & \textbf{AR\% $\uparrow$}
        & \textbf{CR\% $\uparrow$} \\
        \midrule
        Reconstruction Only
        & 47.54 & 61.47 & 58.60 & 70.36 \\
        + Enhanced Regularization (Ours)
        & \textbf{74.90} & \textbf{81.00}
        & \textbf{81.12} & \textbf{86.59} \\
        \bottomrule
    \end{tabular}
\end{table}

\paragraph{Style Information Preservation.}
To evaluate style information preservation, we perform cross-content writer retrieval on unseen writers. Specifically, we freeze the pretrained VAE encoder and its style-aware head, extract features before the writer classification layer, and perform retrieval based on cosine similarity.

As shown in Tab.~\ref{tab:latent_style}, writer classification supervision substantially improves writer retrieval accuracy, indicating that more discriminative style information can be extracted from the latent representations. Our enhanced style regularization further improves retrieval performance on both datasets, demonstrating better generalization to unseen writers.

\begin{table}[h]
    \centering
    \scriptsize
    \captionsetup{skip=1pt}
    \caption{Effect of style-aware supervision on writer retrieval accuracy (\%) for unseen writers.}
    \label{tab:latent_style}
    \setlength{\tabcolsep}{10pt}
    \renewcommand{\arraystretch}{1.1}
    \begin{tabular}{lcc}
        \toprule
        \textbf{VAE Configuration}
        & \textbf{ICDAR-2013}
        & \textbf{OLHWDB-2.0-2.2} \\
        \midrule
        Reconstruction Only 
        & 20.30 & 7.61 \\
        + Regularization~\citep{pan2026diffink}
        & 97.72 & 95.22 \\
        + Enhanced Style Regularization (Ours)
        & \textbf{98.25} & \textbf{95.94} \\
        \bottomrule
    \end{tabular}
\end{table}

These results provide complementary evidence that perceptual enhancement helps preserve task-relevant content and style information in VAE latent representations, providing a more informative representation basis for subsequent writing flow modeling.

\begin{figure}[t]
    \centering
    \includegraphics[width=\linewidth]{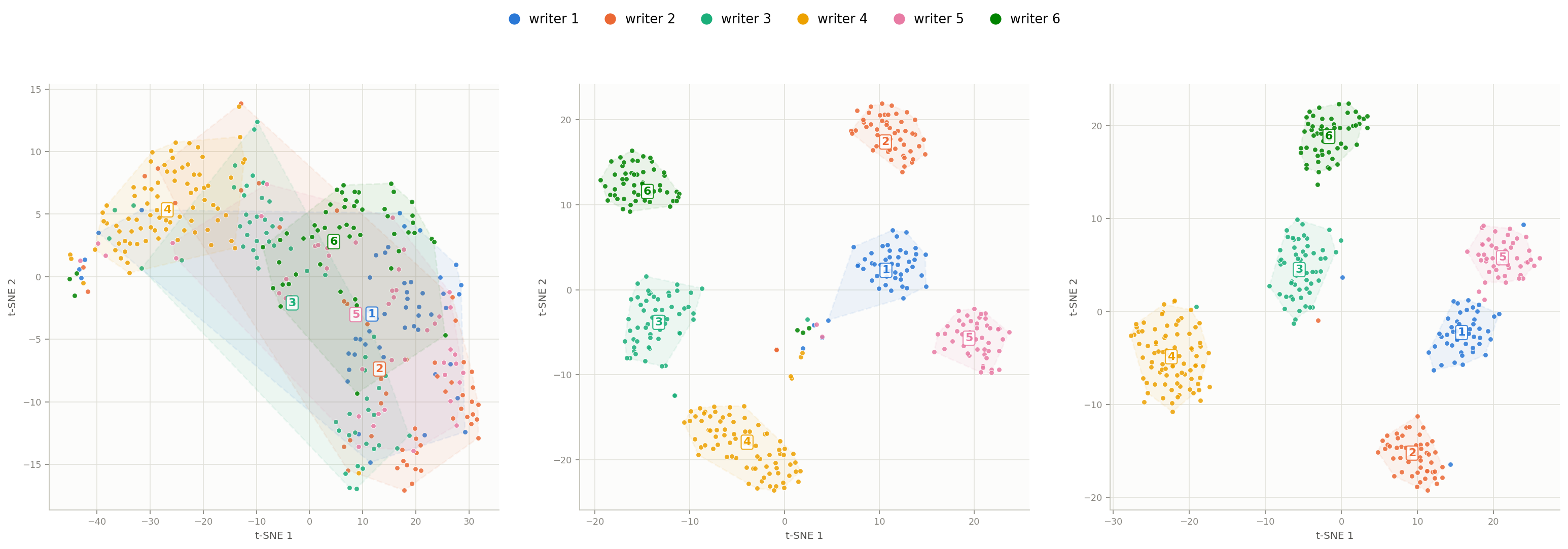}
    
    \caption{
        \textbf{Effect of perceptual enhancement on VAE representations.}
        t-SNE visualization of writer representations in the style-aware feature space under three VAE configurations.
        The baseline VAE without perceptual enhancement exhibits no clear writer-specific clustering.
        Writer classification supervision substantially improves writer separability, but some samples remain near ambiguous class boundaries.
        Our enhanced VAE with additional metric learning objectives further separates these challenging samples and improves intra-writer compactness, demonstrating more discriminative and better-structured style representations.
    }

    \label{fig:style_alignment_tsne}
    \vspace{-5pt}
\end{figure}

\paragraph{Effect of Enhanced Style Regularization.}
To further investigate the effect of enhanced style regularization, we visualize the style-aware feature space under different VAE configurations in Fig.~\ref{fig:style_alignment_tsne}. Writer classification supervision establishes clear writer-specific clusters, while our enhanced regularization further improves intra-writer compactness and separates samples with similar writing styles. The resulting discriminative feature space provides a more effective basis for subsequent Writing-Flow Alignment.

\subsection{Visual Ablation Studies}

\begin{figure}[t]
  \centering
  \captionsetup{skip=3pt}
  \includegraphics[width=0.75\linewidth]{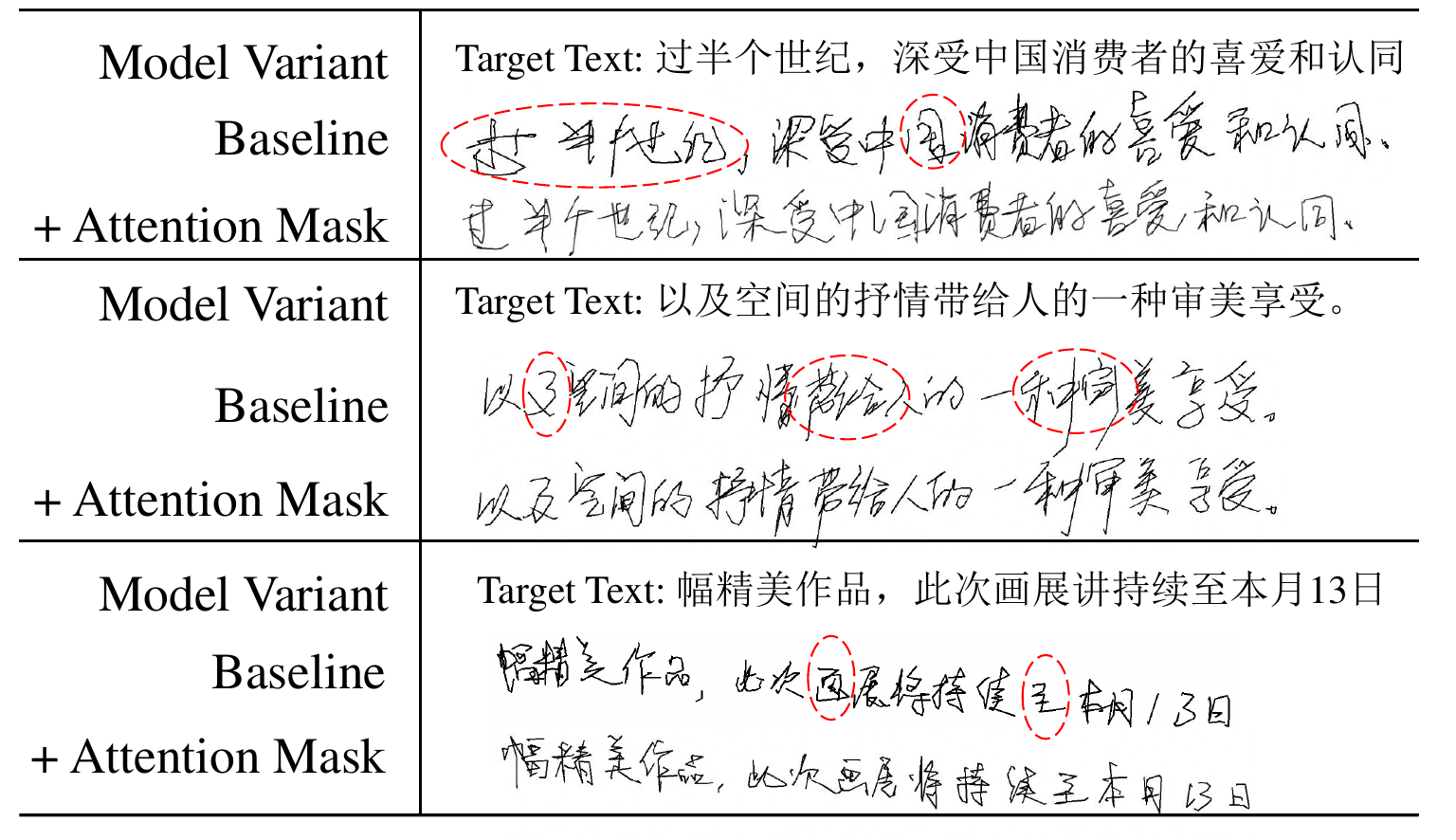}
      \caption{
      \textbf{Visual ablation of the Writing-Flow Mask in Writing Flow DiT.}
      We compare text-line generation results with and without the proposed Writing-Flow Mask. Red regions indicate content generation errors. The Writing-Flow Mask improves content fidelity by better regulating reference--target interaction during writing-flow transfer.
    }
  \label{fig:dit_ablation}
\end{figure}

\paragraph{Effect of Writing-Flow Mask.}
Fig.~\ref{fig:dit_ablation} illustrates the effect of the asymmetric Writing-Flow Mask in Writing Flow DiT. Compared with the variant without the proposed mask, introducing structured reference--target interaction reduces content generation errors, as indicated by the red regions. These observations are consistent with the quantitative improvements in AR and CR reported in the main paper, suggesting that preventing the noisy generation stream from perturbing the reference representation provides a more stable condition for writing-flow transfer.

\begin{figure}[t]
    \centering
    \captionsetup{skip=3pt}
    \begin{subfigure}[t]{\linewidth}
        \centering
        \includegraphics[width=0.95\linewidth]{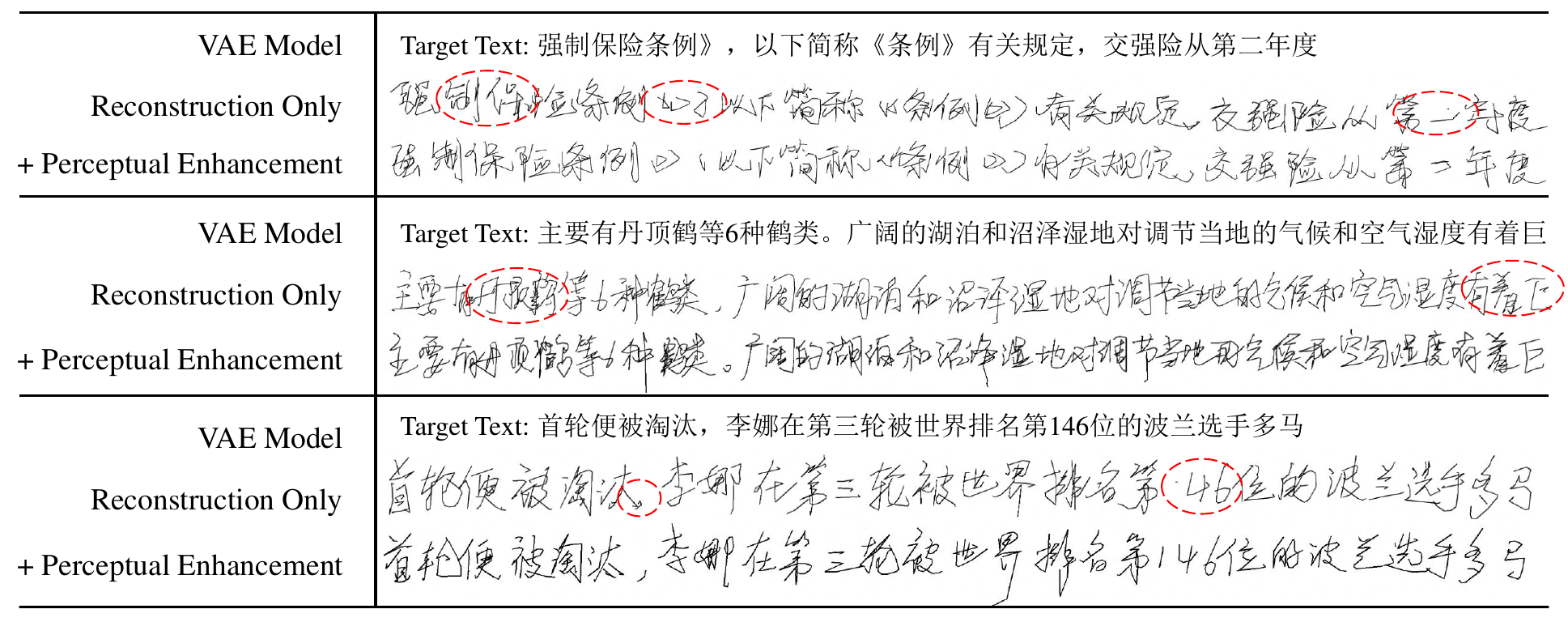}
        \caption{}
        \label{fig:vae_content_ab}
    \end{subfigure}

    \vspace{1mm}

    \begin{subfigure}[t]{\linewidth}
        \centering
        \includegraphics[width=0.95\linewidth]{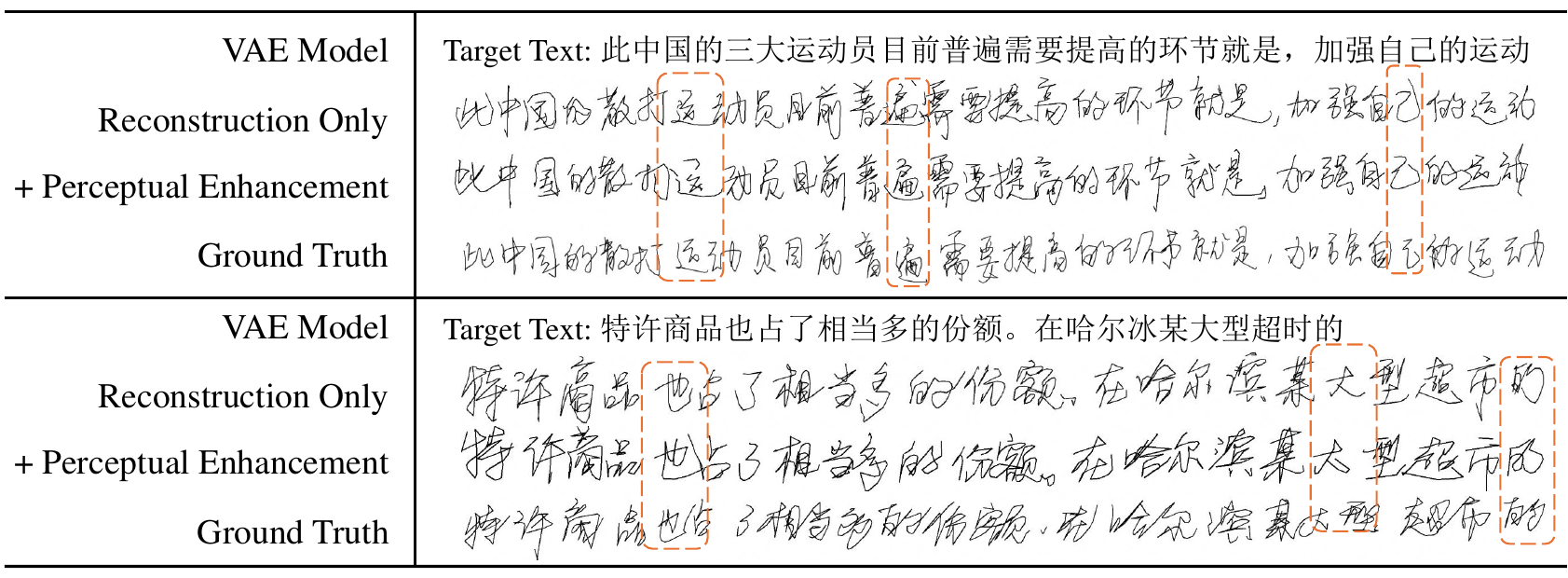}
        \caption{}
        \label{fig:vae_style_ab}
    \end{subfigure}

    \caption{
    \textbf{Effect of VAE perceptual enhancement on downstream generation.}
    (a) Content-aware perceptual enhancement improves downstream content generation accuracy. Red regions indicate character errors produced when using a VAE trained only with reconstruction loss, showing that content-aware features better preserve character quantity and sequence structure.
    (b) Style-aware perceptual enhancement improves writer-style consistency in downstream generation. Yellow regions highlight local handwriting patterns that provide visual evidence of improved consistency with the reference style.
    }
    \label{fig:vae_ablation_vis}
\end{figure}

\paragraph{Effect of VAE Perceptual Enhancement.}
Fig.~\ref{fig:vae_ablation_vis} illustrates the effect of perceptual enhancement in the task-aware VAE on downstream handwriting generation. As shown in Fig.~\ref{fig:vae_content_ab}, content-aware perceptual enhancement helps the latent representation preserve textual structure more effectively. Without this enhancement, the downstream generation model is more likely to produce character omissions, repetitions, or incorrect character counts, as highlighted by the red regions. This effect is particularly noticeable for long Chinese text lines. Fig.~\ref{fig:vae_style_ab} further shows that style-aware perceptual enhancement improves the preservation of writer-specific handwriting characteristics during downstream generation.

\clearpage

\subsection{Additional Qualitative Comparisons and Generation Results}
\begin{figure}[t]
  \centering
  \includegraphics[width=1\linewidth]{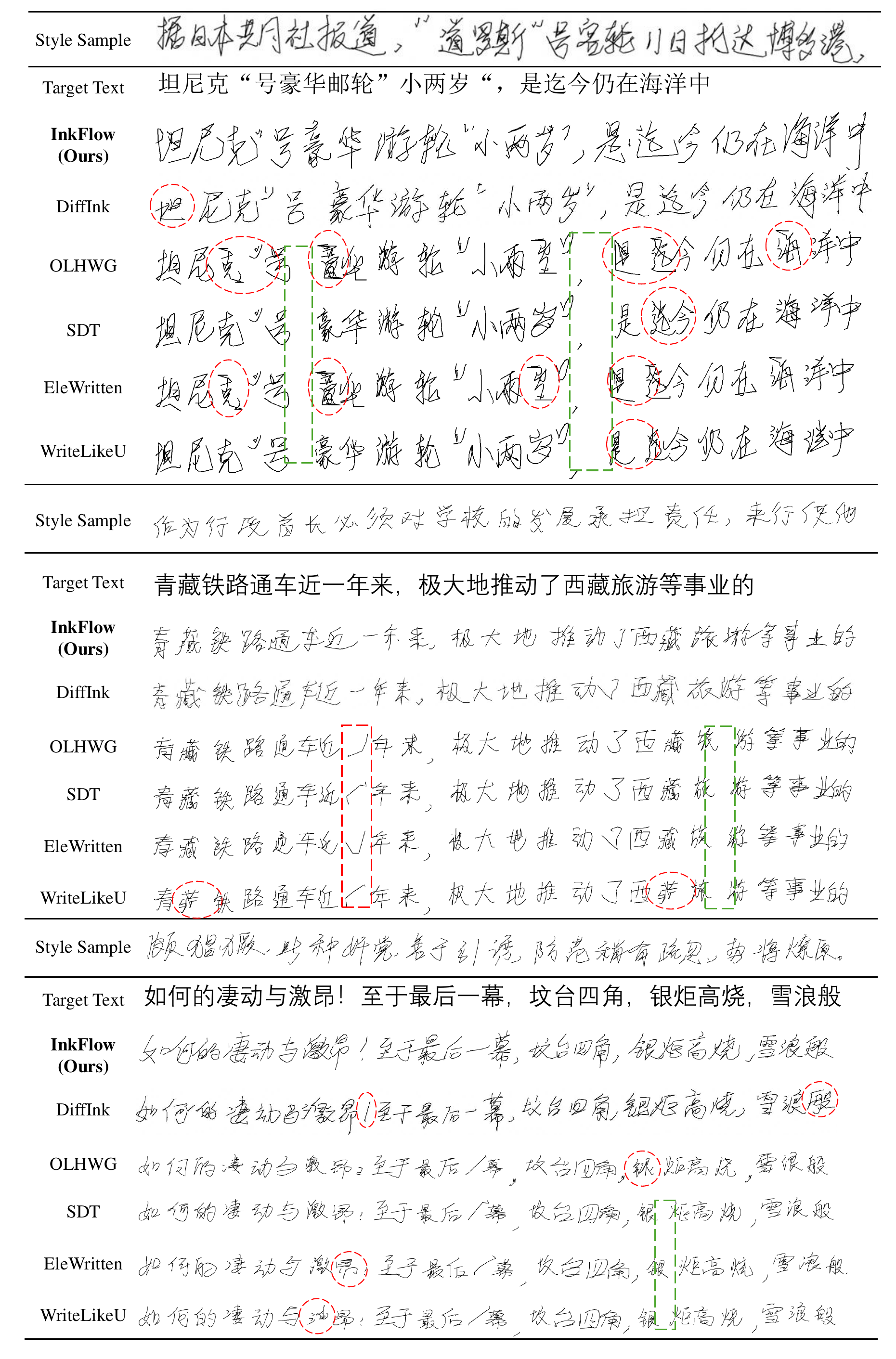}
  \caption{
    \textbf{More Chinese text-line generation results on OLHWDB-2.0-2.2.}
    We present additional qualitative comparisons of InkFlow with baseline methods. Red regions indicate content generation errors, while green regions highlight unnatural local layouts within the generated text lines.
    }
  \label{fig:more_compare_chn}
\end{figure}

\begin{figure}[t]
  \centering
  \includegraphics[width=1\linewidth]{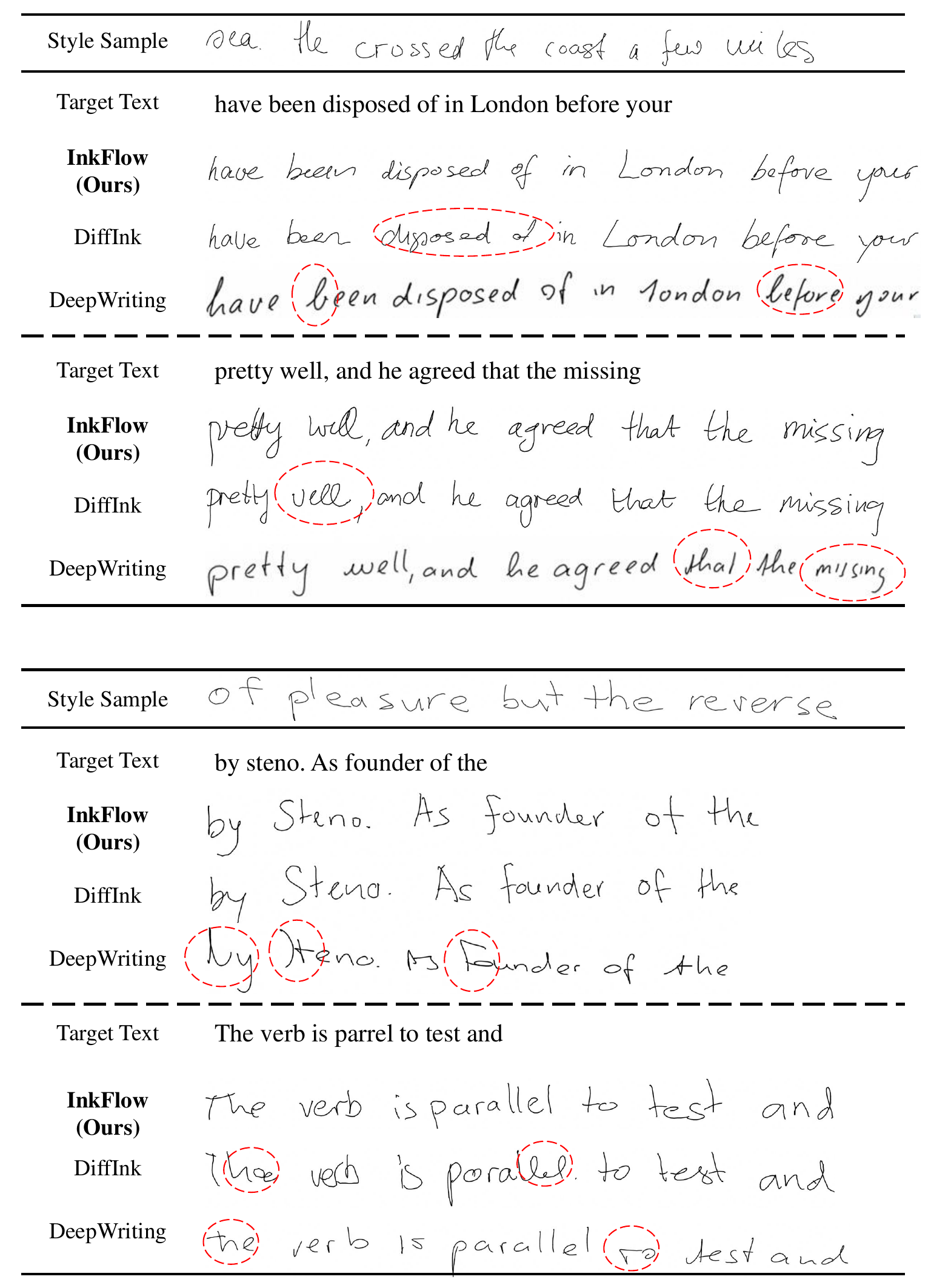}
  \caption{
    \textbf{More qualitative comparisons on the IAM-OnDB benchmark.}
    We present additional English text-line generation results of InkFlow and baseline methods. Red regions highlight textual content that baseline methods fail to generate correctly.
    }
  \label{fig:more_compare_eng}
\end{figure}

We further provide more qualitative comparisons with representative baselines for both Chinese and English handwriting generation. Fig.~\ref{fig:more_compare_chn} presents additional Chinese text-line results, where the red regions highlight content generation errors and the green regions indicate unnatural local layouts. Compared with baseline methods, InkFlow generally produces more accurate textual content while maintaining more coherent character arrangement and text-line structure. Additional English comparisons on IAM-OnDB are shown in Fig.~\ref{fig:more_compare_eng}. The red regions highlight content that baseline methods fail to generate correctly, while InkFlow produces more reliable textual outputs and better preserves the writing characteristics demonstrated by the reference samples.

\begin{figure}[t]
  \centering
  \includegraphics[width=1\linewidth]{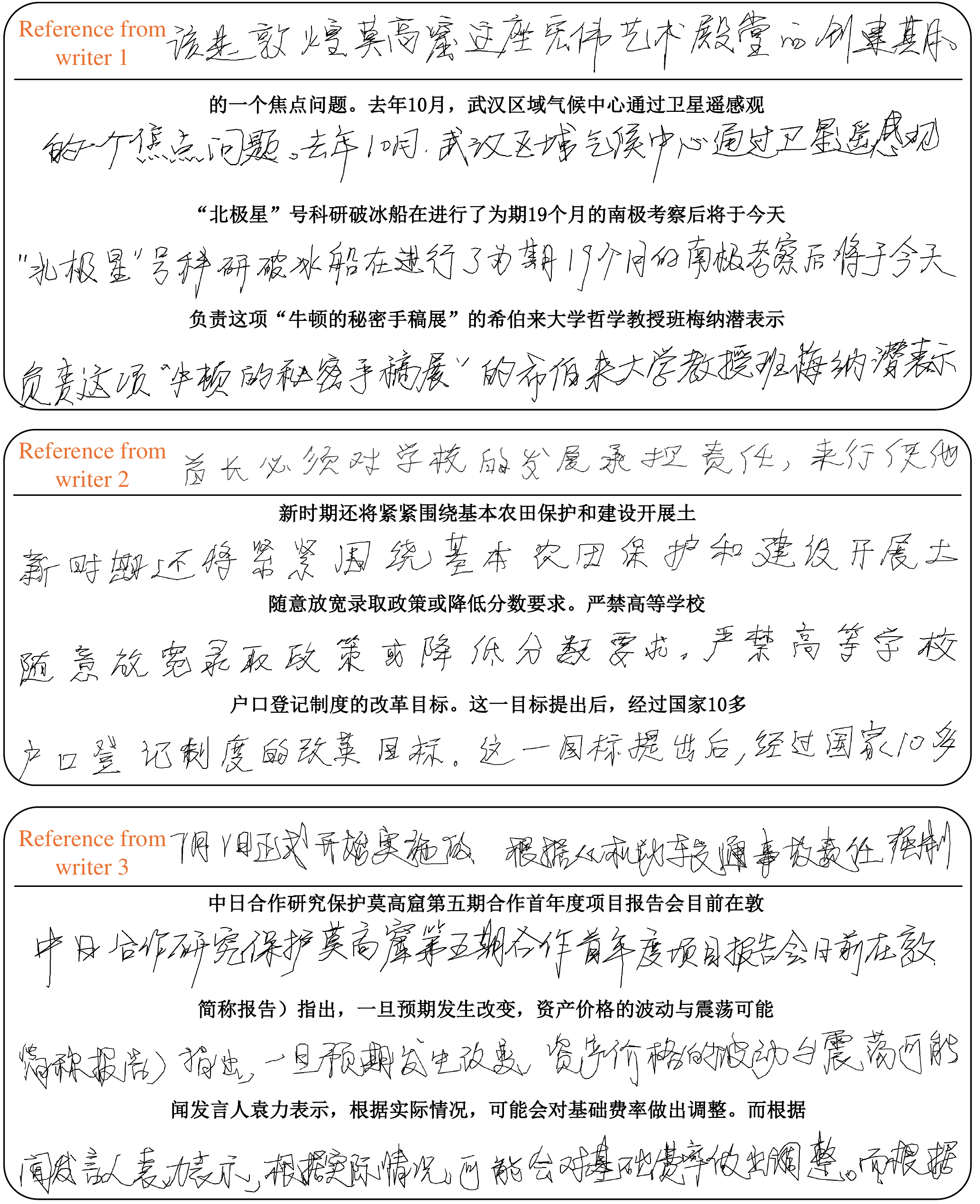}
  \caption{
  \textbf{More generation results by InkFlow (Ours).}
  For each writing style, the first row shows the reference handwriting samples, while the remaining rows present text lines generated by InkFlow under the same style condition.
  }
  \label{fig:more_results_chn}
\end{figure}

\begin{figure}[t]
  \centering
  \includegraphics[width=1\linewidth]{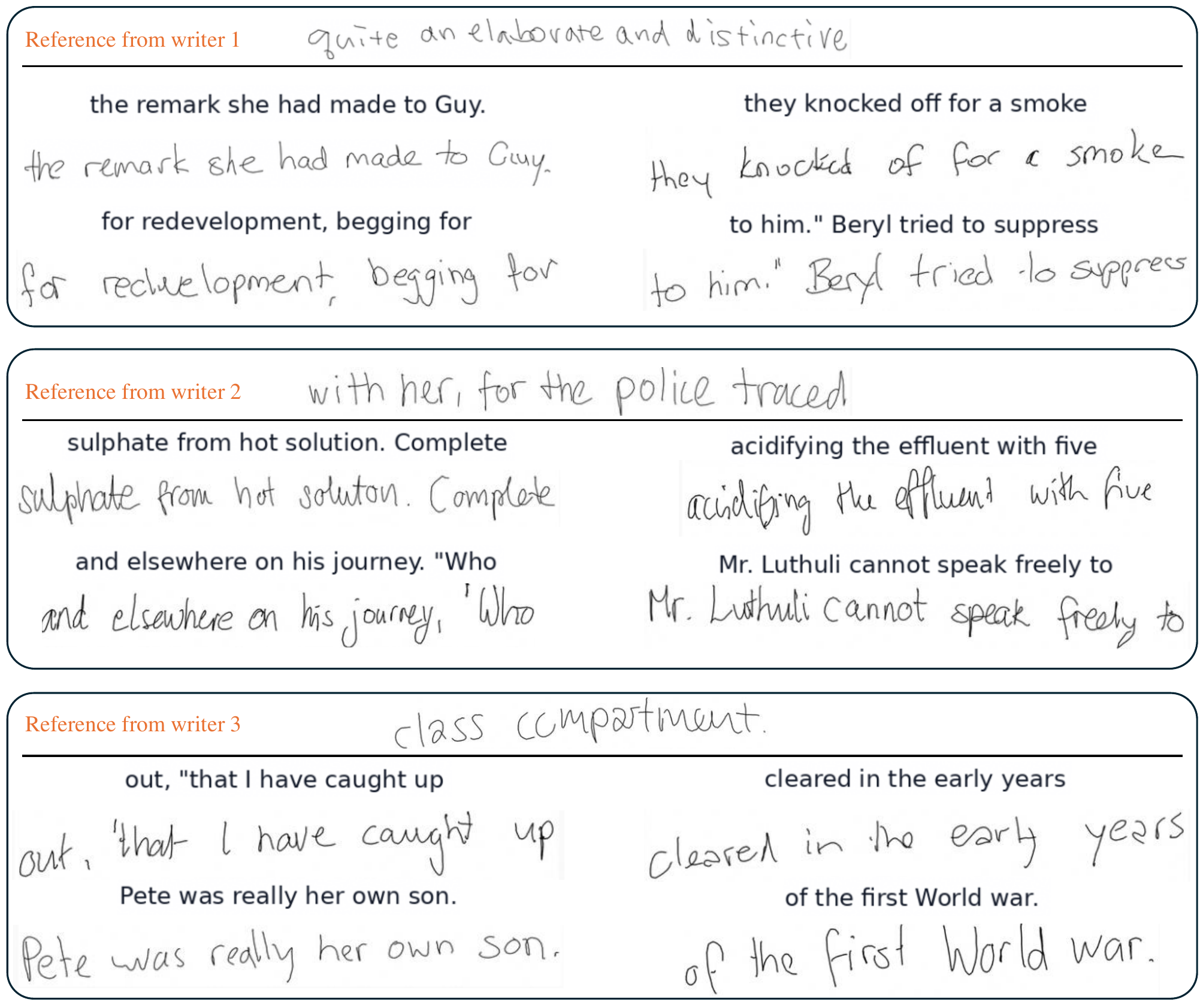}
  \caption{
  \textbf{More English generation results by InkFlow (Ours)}
  For each writing style, the first row shows the reference handwriting samples, while the remaining rows present English text lines generated by InkFlow under the same writing style.
  }
  \label{fig:more_results_eng}
\end{figure}

Finally, we present additional generation results of InkFlow itself to further illustrate its ability to transfer writing characteristics across different contents. Fig.~\ref{fig:more_results_chn} shows Chinese generation examples under multiple writing styles, while Fig.~\ref{fig:more_results_eng} presents the corresponding results for English handwriting. For each writing style, the first row provides the reference handwriting and the remaining rows contain generated text lines with different contents. Across both languages, InkFlow maintains recognizable writer-specific characteristics across multiple generated contents, demonstrating the applicability of writing-flow learning to diverse text-line generation scenarios.

\end{document}